\documentclass[pdflatex,sn-mathphys-ay,iicol]{sn-jnl}

\usepackage{graphicx}
\usepackage{multirow}
\usepackage{amsmath,amssymb,amsfonts}
\usepackage{amsthm}
\usepackage{mathrsfs}
\usepackage[title]{appendix}
\usepackage[table]{xcolor}
\usepackage{textcomp}
\usepackage{manyfoot}
\usepackage{booktabs}
\usepackage{algorithm}
\usepackage{algorithmicx}
\usepackage{algpseudocode}
\usepackage{listings}

\usepackage{comment}
\usepackage[accsupp]{axessibility}
\usepackage{caption}
\usepackage{xcolor}
\usepackage{pifont}
\usepackage{arydshln}

\usepackage{makecell}
\usepackage{placeins}
\usepackage{dblfloatfix}
\usepackage{tabularx}
\usepackage{array}

\newcommand{\orcidid}[1]{\href{https://orcid.org/#1}{\textsuperscript{ORCID}}}

\definecolor{imuyellow}{RGB}{255,242,204}
\definecolor{eventblue}{RGB}{221,235,247}
\definecolor{rgbred}{RGB}{244,204,204}
\definecolor{fusiongreen}{RGB}{226,239,218}
\definecolor{rgbimupurple}{RGB}{217,210,233}
\definecolor{meangray}{RGB}{230,230,230}

\newcommand{\cmark}{\textcolor{blue}{\ding{51}}}
\newcommand{\xmark}{\textcolor{red}{\ding{55}}}

\theoremstyle{thmstyleone}

\theoremstyle{thmstyletwo}

\theoremstyle{thmstylethree}

\begin{document}

\title[EvEgoIMU]{EvEgoIMU: Event-based Egocentric-Inertial 3D Human Motion Capture}

\author*[1]{\fnm{Wataru} \sur{Ikeda}\,\orcidid{0009-0008-0989-9960}}\email{wataru-ikeda@keio.jp}

\author[1]{\fnm{Ryosuke} \sur{Hori}\,\orcidid{0000-0001-5553-2352}}\email{hori-rysk@keio.jp}

\author[1]{\fnm{Mariko} \sur{Isogawa}\,\orcidid{0000-0001-9560-0276}}\email{mariko.isogawa@keio.jp}

\author[1,2]{\fnm{Vladislav} \sur{Golyanik}\,\orcidid{0000-0003-1630-2006}}\email{golyanik@mpi-inf.mpg.de}

\affil[1]{\orgdiv{Graduate School of Science and Technology}, \orgname{Keio University}, \orgaddress{\street{3-14-1 Hiyoshi}, \city{Kohoku-ku}, \postcode{Yokohama 223-8522}, \state{Kanagawa}, \country{Japan}}}

\affil[2]{\orgdiv{Visual Computing and Artificial Intelligence}, \orgname{Max Planck
Institute for Informatics}, \orgaddress{\street{SIC}, \city{Stuhlsatzenhausweg E1 4}, \postcode{Saarbrücken 66123}, \state{Saarland}, \country{Germany}}}

\abstract{
Egocentric 3D human motion capture is a fundamental and challenging problem.
While RGB-based methods achieve high accuracy under favorable conditions, they degrade during fast movements, low-light conditions and severe occlusions.
Alternative visual sensors like event cameras offer high temporal resolution and illumination robustness; however, visual-only modalities remain inherently vulnerable to occluded or out-of-frame body parts. Conversely, inertial measurement units (IMUs) provide motion cues independent of visibility but lack spatial visual context.
To address these limitations, we propose EvEgoIMU for a sensing setting that combines a body-facing monocular event camera with sparse body-worn IMUs for egocentric 3D full-body pose estimation. To the best of our knowledge, this is the first human motion capture setting to combine event and IMU sensing for this task.
Our fusion architecture processes event streams and IMU measurements through dedicated encoders, converting heterogeneous data into spatiotemporal tokens.
Joint queries with temporal cross-attention then aggregate these complementary cues using joint and time-dependent weights.
For evaluation, we construct two real-world event and IMU motion capture datasets: EIHP-FastMotion, focusing on highly dynamic actions, and EIHP-Visibility, targeting severe occlusions and challenging illumination. On EIHP-FastMotion, EvEgoIMU reduces MPJPE relative to EventEgo3D++ and E-3DPSM by 8.4\% and 22.1\%, respectively.
On EIHP-Visibility, it achieves a 49.9\% MPJPE reduction over GlobalPose, while outperforming event-only and IMU-only variants under severe occlusions.
Our project page is available at \url{https://wataru823.github.io/EvEgoIMU/}.
}


\maketitle

\section{Introduction}
\label{sec:intro}

\begin{figure*}[!t]
    \centering
    \includegraphics[width=\textwidth,height=0.42\textheight,keepaspectratio]{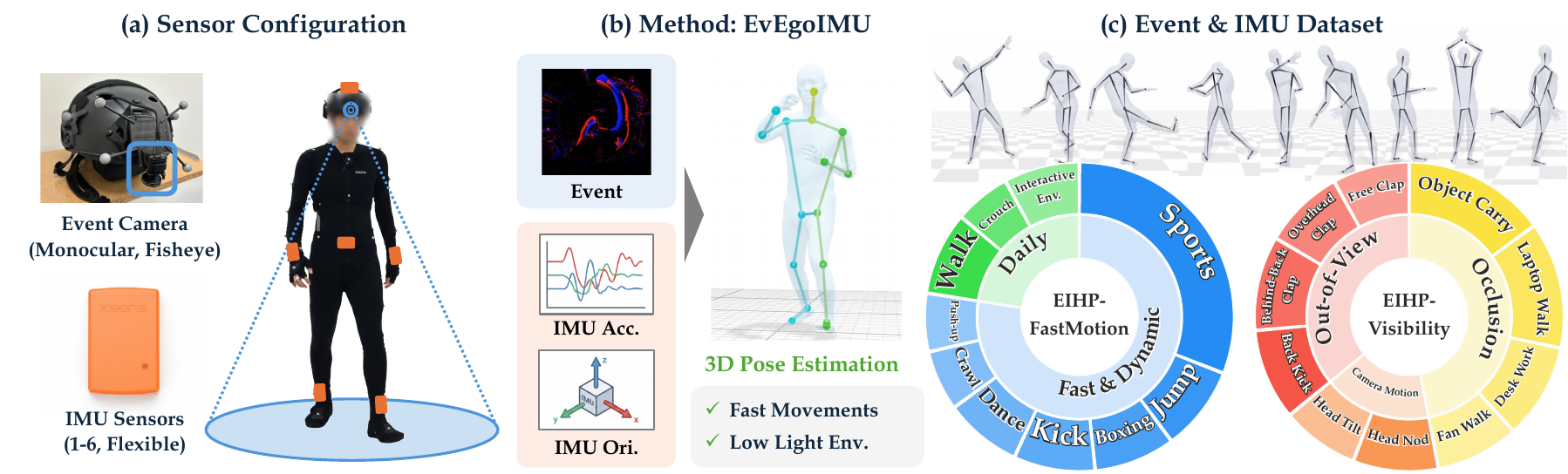}
    \caption{\textbf{Overview of our sensor configuration, the EvEgoIMU approach, and the datasets.} (a) A head-mounted body-facing monocular fisheye event camera and one to six body-worn IMUs. (b) EvEgoIMU jointly exploits event and IMU signals for egocentric 3D pose estimation. (c) We construct two complementary datasets: \textbf{EIHP-FastMotion}, which focuses on rapid and dynamic actions, and \textbf{EIHP-Visibility}, which targets challenging visibility conditions including occlusion, out-of-view body parts, and head-induced camera motion.
 }
    \label{fig:teaser}
\end{figure*}

Egocentric 3D human pose estimation aims to capture human motion using observations from body-mounted devices without requiring large-scale external motion capture systems. It is essential for mobile applications such as AR/VR and embodied AI. Most existing egocentric methods rely primarily on RGB cameras~\citep{EgoRear_2025, EgoAllo_2025, EgoWholeMocap_2024, SceneEgo_2023, UnrealEgo_2022}. While these methods perform well under favourable laboratory conditions and for comparably simple motions, they suffer from critical limitations in mobile, unconstrained environments: fast human motions cause severe motion blur, low-light settings degrade visual features, and camera field-of-view (FOV) limits lead to frequent self-occlusions and invisible body parts.

To address these visual degradations, recent egocentric approaches have increasingly adopted event cameras~\citep{E3DPSM_2026, eventego3d++_2025, d_eventego_2025, eventego3d_2024}. By asynchronously measuring pixel-level intensity changes, event cameras offer high temporal resolution and high dynamic range, mitigating motion blur and lighting extremes~\citep{learning_based_event_survey_2023, event_survey_2020}. Nevertheless, visual-only modalities---whether RGB- or event-based---inherently struggle to recover body parts that are self-occluded or completely outside the egocentric field of view.

This limitation is particularly pronounced in mobile, in-the-wild scenarios, where wearable sensors must operate without external camera support. Inertial measurement units (IMUs) offer a powerful, complementary solution for such mobile setups~\citep{GlobalPose_2025, DiffusionPoser_2024, IMUPoser_2023, PIP_2022}. Because IMUs directly measure acceleration and angular velocity without relying on optical line-of-sight, they remain largely unaffected by visual occlusions and ambient illumination changes. However, IMU-only methods lack spatial visual context and suffer from positional ambiguities for body parts without dedicated sensors.

Therefore, event cameras and IMUs exhibit strong complementarity. Beyond their shared ability to capture high-speed dynamics and operate under low-light conditions, they mutually compensate for each other's spatial limitations: event cameras provide visual context within the field of view, while IMUs capture the motion of invisible or occluded regions. This synergistic combination paves the way for more robust pose estimation than either event-only or IMU-only approaches.

Integrating these two modalities, however, poses key technical challenges. First, their data streams have different structures: event cameras produce dense, asynchronous spatial changes, whereas IMUs provide sparse time-series signals. Second, joint visibility varies dynamically across different body joints (e.g., upper limbs are frequently visible, whereas lower limbs often suffer from self-occlusion). Therefore, the importance of each modality for a specific joint needs to change dynamically over time, rather than relying on uniform feature concatenation.

To overcome these challenges, we consider egocentric motion capture with a head-mounted monocular event camera and one to six IMU sensors attached to the body (Fig.~\ref{fig:teaser}-a). By complementarily leveraging event and IMU signals, the proposed approach enables robust 3D pose estimation even under challenging conditions such as fast human motions and low-light environments (Fig.~\ref{fig:teaser}-b).
We introduce the first human motion capture setting that combines these sensing modalities for egocentric 3D human pose estimation, and propose \textbf{EvEgoIMU} for this setting.
Our framework first employs modality-specific encoders to map the heterogeneous event and IMU inputs into a unified spatiotemporal token representation. Then, to dynamically select the most informative sensor cues for each specific body part, we introduce a temporal cross-attention module guided by joint queries. This architecture allows the model to adaptively aggregate complementary evidence from both modalities based on the target joint and temporal context.

To evaluate this multimodal approach, we construct two real-world event and IMU motion capture datasets (Fig.~\ref{fig:teaser}-c): \textbf{EIHP-FastMotion} and \textbf{EIHP-Visibility}. They provide paired recordings of a head-mounted, body-facing event camera and body-worn IMUs on the head, pelvis, wrists, and ankles, complementing body-facing RGB and IMU datasets such as EMHI~\citep{EMHI_2025} with event-camera recordings. Both datasets are paired with optical motion capture ground truth and SMPL-X~\citep{SMPLX_2019} annotations. Specifically, \textbf{EIHP-FastMotion} provides $\approx$685K ground-truth 3D poses capturing rapid and dynamic motions to analyse our model's capabilities under high-speed movements. In contrast, \textbf{EIHP-Visibility} comprises $\approx$378K ground-truth poses featuring highly challenging scenes with severe self-occlusions, movements outside the camera view, and varying illumination levels.

In our extensive experiments, EvEgoIMU outperforms the evaluated egocentric visual-only (RGB- and event-based) methods~\citep{EgoWholeMocap_2024, eventego3d++_2025, E3DPSM_2026} and IMU-only methods~\citep{PIP_2022, GlobalPose_2025}.
On EIHP-FastMotion, EvEgoIMU reduces MPJPE relative to event-only methods EventEgo3D++~\citep{eventego3d++_2025} and E-3DPSM~\citep{E3DPSM_2026} by 8.4\% and 22.1\%, respectively. On EIHP-Visibility, it achieves a 49.9\% MPJPE reduction over the IMU-only method GlobalPose~\citep{GlobalPose_2025}, while outperforming event-only and IMU-only variants under severe occlusions. Furthermore, a model design study confirms our design choices and core technical contributions, including joint-conditioned spatiotemporal fusion of dense event tokens and sparse per-sensor inertial tokens (Sec.~\ref{sec:Experiments}).

In summary, our main contributions are as follows:
(1) We introduce the first human motion capture setting that combines a body-facing monocular event camera with sparse body-worn IMUs for egocentric 3D full-body pose estimation, and propose \textbf{EvEgoIMU} for this setting.
(2) We design a new token-based cross-modal transformer architecture featuring a temporal cross-attention mechanism guided by joint queries, enabling joint-specific dynamic aggregation of heterogeneous event streams and IMU signals.
(3) We construct two real-world datasets, \textbf{EIHP-FastMotion} and \textbf{EIHP-Visibility}, for evaluating visual-inertial fusion and single-modality robustness across dynamic actions and challenging visibility conditions.

Extensive evaluations demonstrate that EvEgoIMU reduces MPJPE by up to 22.1\% against event-only methods on highly dynamic motions and improves upon IMU-only methods by 49.9\% on EIHP-Visibility, which includes severe occlusions. Action-level evaluations reveal that the most substantial gains occur on challenging sequences. Specifically, our fusion model reduces MPJPE by 24.8\% on Jump compared to E-3DPSM. Against EventEgo3D++, it achieves relative reductions of 22.9\% on Fan Walk, which features severe object occlusion, and 31.5\% on Clap Overhead, where limbs frequently move out of the camera view.
Our datasets and code will be made publicly available upon publication.

\section{Related Work}
\subsection{RGB-based Human Pose Estimation}

To eliminate the need for external infrastructure, egocentric pose estimation using body-mounted cameras has been actively explored. These RGB-based methods are primarily categorized by camera orientation: \textit{world-facing} cameras that capture the environment~\citep{EgoEgo_2023, ReViV_2026, EgoExoMoCap_2026} and \textit{body-facing} (downward) cameras that directly observe the user. While body-facing cameras provide direct visual evidence of the user's limbs, they face two fundamental problems. First, the limited field of view and inherent self-occlusions frequently render body parts completely invisible. Second, RGB sensors suffer from severe motion blur during fast movements and degrade in low-light environments.
To maximize visual coverage and address the first problem (self-occlusion), recent methods tend to increase the number of cameras, employing stereo~\citep{EgoCap_2016, UnrealEgo_2022, EgoPoseFormer_2024} or four-camera setups~\citep{EgoRear_2025, EgoPoseFormerV2_2026}. However, adding more cameras to an HMD inevitably increases its weight, size, and power consumption, making the headset less practical for daily use. Instead of overburdening the head, our approach maintains a lightweight, minimal monocular HMD configuration and distributes the sensing weight across the body using wearable IMUs. Furthermore, while existing event-based egocentric methods successfully address the vulnerabilities of RGB sensors to fast motion and low light, they inherently struggle with invisible body parts. By introducing IMU sensors on limbs prone to out-of-frame motion, our method explicitly tackles these highly challenging poses and severe occlusions that previous visual-only methods cannot resolve.

\subsection{Event-based Human Pose Estimation}

To mitigate the specific vulnerabilities of RGB cameras to motion blur and low illumination, event cameras have emerged as a powerful alternative modality.
Following the orientation split of RGB methods, D-EventEgo~\citep{d_eventego_2025} utilizes a world-facing event camera to indirectly estimate full-body pose from head pose.
For direct body observation, recent methods such as EventEgo3D~\citep{eventego3d_2024}, EventEgo3D++~\citep{eventego3d++_2025}, and E-3DPSM~\citep{E3DPSM_2026} have adopted a single body-facing event camera.
These methods achieve robust egocentric pose estimation even under rapid motion and challenging lighting conditions.
Despite these meaningful advancements, existing event-only body-facing methods share a physical limitation with monocular RGB setups: they cannot reconstruct body parts that are self-occluded by the user's body or fall completely outside the camera's field of view. To overcome this limitation, we integrate body-worn IMU sensors that can capture the motion of these invisible regions.

\subsection{IMU-based Human Pose Estimation}
Inertial Measurement Units (IMUs) provide an effective alternative that does not rely on visual observations. By directly measuring acceleration and angular velocity at high sampling rates, they are robust to visual occlusions and lighting changes. IMU-based pose estimation has progressed from dense sensor suits to sparse setups using only a small number of wearable sensors~\citep{DiffusionPoser_2024, DynaIP_2024, DIP_2018, LIP_2024, IMUPoser_2023}. To mitigate sensor drift, these methods often employ physics-based optimization, geometric constraints, or learned motion priors~\citep{sMEKF_2019, PIP_2022, PNP_2024, UIP_2024, MobilePoser_2024, GlobalPose_2025}. While IMU-only methods can achieve high accuracy in certain settings, they lack spatial visual context because they only capture local inertial dynamics. Consequently, they cannot directly observe positional relationships between uninstrumented joints, which can lead to drift and accumulated error.
To mitigate these errors and achieve higher overall accuracy, we incorporate a body-facing event camera to provide the necessary spatial visual context, aiming to mutually compensate for the unobservable joint information of each modality.

Beyond improving accuracy under a fixed sensor layout, recent works have explored flexibility in the number and placement of IMUs. For instance, IMUPoser~\citep{IMUPoser_2023} accepts whichever subset of phone-, watch-, and earbud-mounted IMUs is available. DiffusionPoser~\citep{DiffusionPoser_2024} supports arbitrary combinations of up to thirteen IMUs or pressure insoles without retraining. In the context of visual-inertial systems, Ego4o~\citep{Ego4o_2025} handles variable IMU availability alongside a world-facing RGB camera by training with random sensor subsets. More recently, IMUCoCo~\citep{IMUCoCo_2025} encodes continuous body-surface coordinates, allowing arbitrary sensor placement. While these methods establish sensor-configuration flexibility as an important design objective, none address the joint-specific fusion of a body-facing event camera with variable IMU subsets.

Addressing this practical need, our framework can be adapted to configurations ranging from one to six IMUs placed on the head, pelvis, wrists, and ankles. The joint-query cross-attention mechanism learns to associate each available IMU token with the relevant body-joint representations. Starting from a model pre-trained on the full six-IMU configuration, we fine-tune the network for the selected sensor subset, such as a sparse three-IMU setup. This procedure produces a model that combines event and IMU inputs and is tailored to the selected IMU configuration. Extending this framework to continuous, uncalibrated sensor placement remains a direction for future work.

\subsection{Multimodal Sensor Fusion for Human Pose Estimation}
Recently, multimodal approaches have been explored to overcome the limitations of individual sensing modalities. Several existing visual-inertial systems combine a head-mounted RGB camera with IMUs. The majority of these setups rely on \textit{world-facing} cameras~\citep{Egolocate_2023, MocapEvery_2024, Ego4o_2025, Head2Body_2025}: While those are useful for visual SLAM and environmental interaction, they barely observe the user's body. As a result, the pose estimation relies almost entirely on the IMU data, which diverges from our goal of utilizing direct visual observations of the body and combining different measurement types of the human body.

For \textit{body-facing} capture, existing RGB and IMU methods such as MEPoser, proposed alongside the EMHI dataset~\citep{EMHI_2025}, and SAME~\citep{SAME_2026} employ stereo cameras alongside body-worn IMUs.
MEPoser uses CNN feature encoders and LSTM temporal modeling. SAME combines stereo RGB with five IMUs and uses cross-attention, while its modality encoders are based on CNNs and MLPs rather than Transformers. These methods are the closest prior body-facing visual-inertial settings, but use stereo RGB rather than a monocular event camera.

To integrate these heterogeneous modalities, our framework builds upon transformer architectures and the concept of \textit{joint queries}. Transformer-based pose estimators have increasingly adopted learnable joint-specific representations to extract structured pose information from visual features. Early approaches such as MvP~\citep{MvP_2021} explicitly formulated skeleton joints as learnable \textit{joint queries} that attend to multi-view image features for 3D pose regression. This query-based formulation has subsequently been adopted in RGB-based egocentric pose estimators~\citep{UnrealEgo2_2024, EgoPoseFormer_2024} and, more recently, in event-based egocentric pose estimation. For example, E-3DPSM~\citep{E3DPSM_2026} employs learnable joint queries in a transformer decoder to extract joint-aware representations from event features.

Joint queries and cross-attention are therefore not new by themselves. Our method uses them for a different fusion problem: joint-conditioned spatiotemporal aggregation of dense event-patch tokens and sparse per-sensor inertial tokens. The methodological contribution is this task-specific fusion design, while the sensing contribution is the combination of a body-facing monocular event camera and sparse body-worn IMUs.

\section{Method}
\label{sec:method}

\begin{figure*}[!t]
    \centering
    \includegraphics[width=\textwidth,height=0.52\textheight,keepaspectratio]{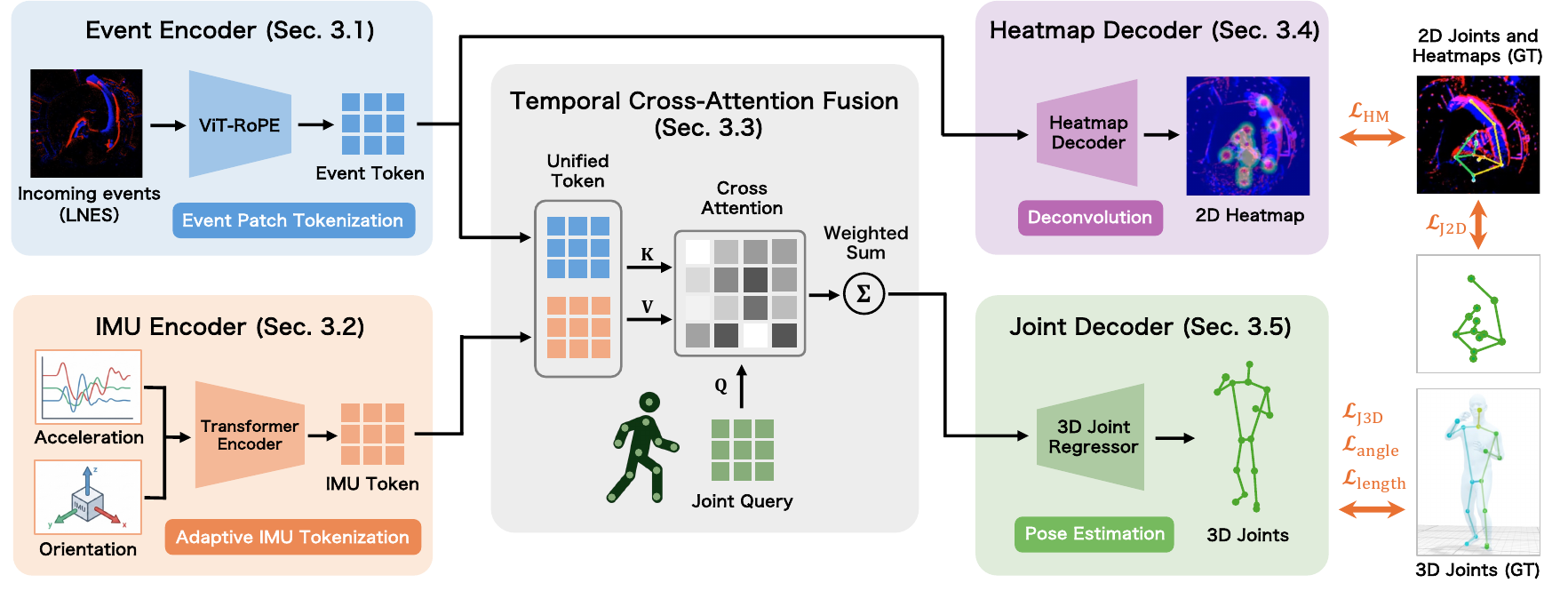}
    \caption{Overview of the proposed \textbf{EvEgoIMU} framework. The \textbf{Event Encoder} (Sec.~\ref{subsec:EventEncoder}) and \textbf{IMU Encoder} (Sec.~\ref{subsec:IMUEncoder}) project heterogeneous event streams and sparse inertial signals into a unified token representation. The \textbf{Temporal Cross-Attention Fusion} (Sec.~\ref{subsec:CrossAttention}) module dynamically aggregates these tokens using joint-specific queries to handle varying sensor dependencies. To stabilize training and preserve spatial grounding, the \textbf{Heatmap Decoder} (Sec.~\ref{subsec:HeatmapDecoder}) provides auxiliary 2D joint supervision. Finally, the \textbf{Joint Decoder} (Sec.~\ref{subsec:JointModule}) regresses the 3D joint coordinates while ensuring structural consistency.}
    \label{fig:method_overview}
\end{figure*}

Our goal is to estimate the egocentric 3D full-body pose, denoted as the 3D joint coordinates $\hat{\mathbf{P}}_{3D} \in \mathbb{R}^{B \times T \times J \times 3}$, from a head-mounted event camera stream represented by the batched LNES tensor $\mathbf{X}_{\text{LNES}} \in \mathbb{R}^{B \times T \times C \times H \times W}$ and a sparse set of body-worn IMU signals arranged as $\mathbf{X}_{\text{imu}} \in \mathbb{R}^{B \times T \times N \times d_{\text{imu}}}$, as illustrated in Fig.~\ref{fig:method_overview}. Here, $B$, $T$, $C$, $H$, and $W$ denote the batch size, number of event frames, event channels, image height, and image width, respectively; $N$ is the number of sensor slots, $d_{\text{imu}}$ is the per-sensor IMU feature dimension, and $J$ is the number of joints. The main difficulty lies in effectively fusing these two radically different modalities. First, their data formats differ substantially; event data provides high-density spatial pixel information, whereas IMUs yield sparse time-series signals. Simple concatenation uniformly mixes these disparate types, making it ineffective. Second, the most informative sensor modality varies by joint; visible torsos and arms rely on events, whereas occluded limbs rely on their mounted IMUs. Addressing these issues requires a carefully designed architecture. The proposed framework consists of five main components. The Event Encoder (Sec.~\ref{subsec:EventEncoder}) and IMU Encoder (Sec.~\ref{subsec:IMUEncoder}) first project the heterogeneous inputs into a common token representation. The Temporal Cross-Attention Fusion mechanism (Sec.~\ref{subsec:CrossAttention}) then employs joint-specific queries to dynamically change the importance of the event and IMU tokens depending on the joint. Following this, the Heatmap Decoder (Sec.~\ref{subsec:HeatmapDecoder}) provides auxiliary visual supervision by predicting 2D joint heatmaps, and the Joint Decoder (Sec.~\ref{subsec:JointModule}) regresses the final 3D joint positions.

\subsection{Event Encoder}
\label{subsec:EventEncoder}
A central difficulty in fusing event and IMU data is their disparate formats. Because simply concatenating them uniformly mixes heterogeneous data types, they must be converted into a common token representation. The Event Encoder addresses this by extracting the spatial structure and motion of the body within the field of view from the high-density event frames and projecting them into unified tokens.

Before being fed to the network, the raw event stream $\mathcal{E}_{\text{evt}}$ is converted into a dense frame-based representation using LNES (Locally Normalised Event Surfaces)~\citep{Eventhands_2021}. Specifically, the event history at each pixel is accumulated based on the normalized timestamp difference $(t_i - t_0) / \tau$, where $t_i$ is the event timestamp, $t_0$ is the start time of the temporal window, and $\tau$ is the window width. We then extract the most recent $T$ frames, obtaining a sequence $\mathbf{X}_{\text{LNES}} \in \mathbb{R}^{B \times T \times C \times H \times W}$, where $B$, $C$, $H$, and $W$ denote the batch size, number of channels, height, and width, respectively. This representation preserves the high temporal resolution of event cameras while suppressing noise.

The LNES frames are processed by a ViT-RoPE encoder to obtain visual tokens $\mathbf{Z}_{\text{evt}}\in\mathbb{R}^{B\times T\times N_p\times D}$, where $N_p$ is the number of tokens per frame and $D$ is their dimension.

\subsection{IMU Encoder}
\label{subsec:IMUEncoder}
Bridging the format gap also requires aligning the inertial data with the visual features. The IMU Encoder achieves this by extracting the motion information of each mounted body part from the time-series acceleration and rotation signals and transforming them into the same common token representation. By representing the observations of each sensor as independent tokens, this design also allows the network to flexibly accommodate varying sensor configurations.

Given a set of IMU sensors $\mathcal{S} = \{s_1, \dots, s_N\}$, the input tensor $\mathbf{X}_{\text{imu}}$ comprises time-series data from each sensor $s_n \in \mathcal{S}$. For EvEgoIMU, each sensor provides an absolute 3D acceleration in $\mathrm{m/s^2}$ and an absolute $3\times3$ orientation matrix, both expressed in the common world coordinate system. We convert the first two columns of the orientation matrix to the continuous 6D rotation representation~\citep{Continuity_2019} and concatenate it with acceleration, yielding $\mathbf{x}_{t,n}\in\mathbb{R}^{9}$.

In our design, the independence of each sensor is explicitly preserved through an adaptive tokenization scheme. Spatial and temporal positional encodings are first added to the sensor features to incorporate sensor identity and temporal information. The resulting features are processed by a Transformer Encoder to produce independent IMU tokens $\mathbf{Z}_{\text{imu}} \in \mathbb{R}^{B \times T \times N \times D}$, where $N$ is the number of available IMU sensors.

\subsection{Temporal Cross-Attention Fusion}
\label{subsec:CrossAttention}
Beyond the format gap, another difficulty arises because the most effective sensor information differs for each joint. Event observations provide spatial information that is highly effective for the torso and arms within the field of view, while IMU signals provide motion information that is essential for the specific body parts they are attached to. Because simple concatenation cannot handle these joint-specific differences, the network must dynamically vary the importance of events and IMUs depending on the joint. The Temporal Cross-Attention mechanism is introduced specifically to manage these varying dependencies.

First, modality-specific type embeddings are added to distinguish event tokens $\mathbf{Z}_{\text{evt}}$ from IMU tokens $\mathbf{Z}_{\text{imu}}$, and temporal positional encodings indicate their time steps. At each time step, the event and IMU tokens are concatenated after these embeddings are added. The tokens from all $T$ frames are then flattened along the temporal and token dimensions to form the multimodal dictionary $\mathbf{D}\in\mathbb{R}^{B\times T(N_p+N)\times D}$.

Next, joint query tokens $\mathbf{Q}$ are generated to selectively aggregate information for each body joint. Let $t_c$ denote the index of the central frame in the temporal window. For joint $j$ and output time $t$, the query is
\begin{equation}
\mathbf{q}_{t,j}=\frac{1}{N_p}\sum_{i=1}^{N_p}\mathbf{Z}_{\mathrm{evt},t_c,i}+\mathbf{e}_{j}+\mathbf{p}^{q}_{t},
\label{eq:joint_query}
\end{equation}
where $\mathbf{e}_{j}$ and $\mathbf{p}^{q}_{t}$ are learnable joint and temporal embeddings.

For fusion, the $T\times J$ joint queries are flattened and used as queries in multi-head cross-attention, while the multimodal dictionary $\mathbf{D}$ serves as both keys and values. The attended features are added to the original queries and layer-normalized. Self-attention and a feed-forward network then model dependencies among the joint-time tokens. Finally, the tokens are reshaped into $\mathbf{F}_{\text{joint}}\in\mathbb{R}^{B\times T\times J\times D}$. Each query therefore aggregates event and IMU information across the temporal window.

\subsection{Heatmap Decoder}
\label{subsec:HeatmapDecoder}
A 2D Heatmap Decoder is introduced as auxiliary supervision to ensure that the event tokens retain their spatial grounding on the image plane. This module stabilizes the final 3D pose estimation by explicitly encouraging the event encoder to capture 2D joint locations. Structurally, the visual patch tokens $\mathbf{Z}_{\text{evt}}$ are rearranged back into their original spatial layout and processed by transposed convolution layers to predict joint-specific 2D heatmaps. The auxiliary objective encourages the tokens used for multimodal fusion to retain information relevant to 2D joint localization.

To supervise this decoding process, we utilize 2D ground-truth coordinates to generate target heatmaps. Specifically, a 2D Gaussian distribution is applied around the projected ground-truth position of each joint, creating a soft target that accommodates minor localization uncertainties. The decoder is then optimized using a heatmap loss $\mathcal{L}_{\text{HM}}$, defined as the Mean Squared Error (MSE) between the predicted heatmaps and the ground-truth Gaussian heatmaps. This auxiliary loss is computed during training; the decoder also runs during inference as part of the model forward pass.

\subsection{Joint Decoder}
\label{subsec:JointModule}
The Joint Decoder further stabilizes the estimation process by reconstructing a kinematically valid human skeleton. It is designed to consider not only 3D joint positions but also structural properties such as joint angles and bone lengths. The decoder infers the 3D joint coordinates from the refined joint features $\mathbf{F}_{\text{joint}}$ produced by the Temporal Cross-Attention module. Specifically, the joint features are passed through a regression head implemented as a multilayer perceptron consisting of linear and normalization layers. The head outputs the predicted 3D joint coordinates $\hat{\mathbf{P}}_{3D} \in \mathbb{R}^{B \times T \times J \times 3}$.

To supervise the predicted poses, we employ multiple loss terms that enforce both positional accuracy and the structural consistency of the human skeleton. The 3D Joint Loss $\mathcal{L}_{\text{J3D}}$ is defined as the MSE between the predicted and ground-truth 3D joint coordinates. To provide coordinate-level supervision for the predicted heatmaps, a 2D Joint Coordinate Loss $\mathcal{L}_{\text{J2D}}$ measures the MSE between the ground-truth 2D joint coordinates, obtained by projecting the ground-truth 3D joints onto the image plane, and the 2D coordinates extracted from the predicted heatmaps.

In addition, we use two kinematic regularization terms to preserve plausible body structure: the Bone Angle Loss $\mathcal{L}_{\text{angle}}$, which enforces directional consistency between predicted and ground-truth parent--child joint vectors via cosine similarity, and the Bone Length Loss $\mathcal{L}_{\text{length}}$, which constrains their lengths using an MSE penalty. The total loss, including $\mathcal{L}_{\text{HM}}$ described in Sec.~\ref{subsec:HeatmapDecoder}, is defined as:

\begin{equation}
\begin{aligned}
\mathcal{L}_{\text{total}} ={}& \lambda_{\text{HM}} \mathcal{L}_{\text{HM}}
 + \lambda_{\text{J3D}} \mathcal{L}_{\text{J3D}}
 + \lambda_{\text{J2D}} \mathcal{L}_{\text{J2D}} \\
&+ \lambda_{\text{angle}} \mathcal{L}_{\text{angle}}
 + \lambda_{\text{length}} \mathcal{L}_{\text{length}},
\end{aligned}
\end{equation}
where $\lambda_{\text{HM}}, \lambda_{\text{J3D}}, \lambda_{\text{J2D}}, \lambda_{\text{angle}}$, and $\lambda_{\text{length}}$ are weighting coefficients for their respective loss terms.

\section{Our Datasets}
\label{sec:eihp}

\begin{table*}[t]
\centering
\caption{
Comparison of body-facing egocentric 3D human pose datasets.
Body Cam.: the number and modality of body-facing cameras.
IMU: the number of body-worn IMUs.
GT: the number of ground-truth 3D poses actually used after temporal sampling for model input.
Subj.: the number of subjects.
Act.: the number of action categories.
Low-light: sequences captured under low-light conditions.
Fast: sequences explicitly involving fast motion.
Vis.: sequences explicitly designed with object occlusion or out-of-view body parts.
}

\label{tab:dataset_comparison}
\small
\setlength{\tabcolsep}{8pt}
\resizebox{\textwidth}{!}{
\begin{tabular}{lcccccccc}
\toprule
& \multicolumn{2}{c}{\textbf{Sensing Setup}}
& \multicolumn{3}{c}{\textbf{Dataset Statistics}}
& \multicolumn{3}{c}{\textbf{Challenging Conditions}} \\
\cmidrule(lr){2-3}
\cmidrule(lr){4-6}
\cmidrule(lr){7-9}
\textbf{Dataset}
& \textbf{Body Cam.} & \textbf{IMU}
& \textbf{GT} & \textbf{Subj.} & \textbf{Act.}
& \textbf{Low-light} & \textbf{Fast} & \textbf{Vis.} \\
\midrule
\textbf{EgoPW-Scene} & 1$\times$ RGB & -- & 92K & 5 & -- & \xmark & \xmark & \cmark \\
\textbf{EgoBody3M} & 4$\times$ RGB & -- & 3.4M & 120 & 30 & \xmark & \xmark & \xmark \\
\textbf{Eva-3M} & 2$\times$ RGB & -- & 3.0M & 31 & 24 & \xmark & \xmark & \cmark \\
\textbf{Ego4View-RW} & 4$\times$ RGB & -- & 232K & 25 & -- & \xmark & \xmark & \cmark \\
\textbf{EMHI} & 2$\times$ RGB & \textbf{5} & 3.07M & 58 & 39 & \cmark & \xmark & \xmark \\
\cmidrule(lr){1-9}
\textbf{EE3D-R} & \textbf{1$\times$ Event} & -- & 279K & 12 & 10 & \xmark & \cmark & \xmark \\
\textbf{EE3D-W} & \textbf{1$\times$ Event} & -- & 209K & 6 & 10 & \xmark & \cmark & \xmark \\
\rowcolor{gray!15}
\textbf{EIHP-FastMotion (Ours)} & \textbf{1$\times$ Event} & \textbf{6} & 685K & 10 & 10 & \xmark & \cmark & \xmark \\
\rowcolor{gray!15}
\textbf{EIHP-Visibility (Ours)} & \textbf{1$\times$ Event} & \textbf{6} & 378K & 7 & 10 & \cmark & \cmark & \cmark \\

\bottomrule
\end{tabular}}
\end{table*}

Existing egocentric 3D human pose estimation datasets can be broadly categorised into event-camera-based and IMU-based datasets.
The EE3D-R, EE3D-S, and EE3D-W datasets associated with prior event-based methods~\citep{eventego3d_2024,eventego3d++_2025} provide event recordings but lack body-worn IMUs.
Existing RGB and IMU resources use different camera configurations: EgoLocate, EgoHDM, and Mocap Everyone Everywhere mainly rely on AMASS and TotalCapture with real or synthetic world-facing head-mounted views, while HPS provides real-world recordings from world-facing RGB cameras and IMUs~\citep{Egolocate_2023,EgoHDM_2024,MocapEvery_2024,HPS_2021}. Nymeria also uses world-facing RGB and IMU sensing, whereas EMHI uses body-facing stereo RGB with IMUs~\citep{Nymeria_2024,EMHI_2025}.
RELI11D~\citep{RELI11D_2024} synchronously records RGB, event, LiDAR, and IMU modalities for global human pose estimation, but uses an exocentric event camera in a stationary external-view setting rather than a mobile egocentric setup. In contrast, to the best of our knowledge, no public dataset combines a body-facing monocular event camera with sparse body-worn IMUs for egocentric full-body pose estimation.
Table~\ref{tab:dataset_comparison} summarizes this comparison against representative body-facing egocentric 3D human pose datasets in terms of sensing setup, dataset scale, and coverage of challenging conditions.
To address this gap, we construct EIHP-FastMotion and EIHP-Visibility.

\textbf{EIHP-FastMotion} and \textbf{EIHP-Visibility} are two real-world datasets for egocentric full-body motion capture. EIHP-FastMotion uses the same action categories as EE3D-R~\citep{eventego3d_2024} and follows its recording setup. This setup enables direct comparison with existing methods and measures the benefit of multimodal fusion under similar conditions. EIHP-FastMotion contains 685K frames, compared with 279K frames in EE3D-R (Table~\ref{tab:dataset_comparison}), and uses different subjects and event recordings. It also provides six synchronized body-worn IMU streams and uses a lightweight headset with a specialized helmet and a 16\,g DVXplorer Micro event camera. This setup reduces inertia and physical encumbrance during aggressive motions.
\textbf{EIHP-Visibility} is a real-world dataset for more challenging scenes involving self-occlusion, out-of-frame body-part motion, head-induced camera motion, and multiple illumination levels. It tests the benefit of IMUs when visual evidence is missing and evaluates performance in dark conditions, where RGB recordings are expected to perform poorly.

Both datasets record event streams and IMU measurements and obtain ground-truth 3D poses from an OptiTrack optical motion capture system~\citep{OptiTrack_MotionCapture}. The poses are represented as SMPL-X~\citep{SMPLX_2019} parameters. OptiTrack measurements, marker-derived poses, and ground-truth camera poses are used only to construct training and evaluation annotations; they are not inputs at inference time. To enable discrete pose evaluation on asynchronous event streams, events are binned into synchronized temporal windows at 60\,Hz (16.7\,ms intervals), matching the optical motion capture sampling rate.

\par\addvspace{5pt}
\noindent\textbf{Dataset Statistics.}
EIHP-FastMotion captures ten subjects performing ten types of actions that encompass both daily activities and rapid movements: walking, crouching, push-ups, boxing, kicking, dancing, interacting with the environment, crawling, sports, and jumping. Comprising 684,538 frames and approximately 190 minutes of synchronized data, it represents the longest recording duration among existing real-world egocentric event-based pose datasets, as shown in Table~\ref{tab:dataset_comparison}.

Designed to pose a more challenging task, EIHP-Visibility involves seven subjects engaged in ten action categories distinct from those in EIHP-FastMotion. These include carrying objects, walking with a laptop, fanning oneself while walking, leg movements at a desk, backward kicks, side-to-side and back-and-forth head movements, overhead and behind-the-back clapping while walking, and free clapping. This dataset spans 378,269 frames over approximately 105 minutes of synchronized data. To introduce complex real-world scenarios, subjects perform these actions across three lighting conditions: bright, moderately dark, and very dark. Through this design, the recordings capture visual difficulties such as self-occlusions, out-of-view body parts, head-induced camera motion, and reduced visibility in low-light environments.

\par\addvspace{5pt}
\noindent\textbf{Data Acquisition.}
We provide a high-fidelity 3D skeleton reference for every frame by recording SMPL-X~\citep{SMPLX_2019} body parameters, obtained through processing optical motion capture marker data with Mosh++~\citep{mosh++_2019}.
In the egocentric setup, subjects wore a helmet with a body-facing fisheye event camera rigidly mounted on it. Both datasets use fisheye lenses with the same 190$^\circ$ field of view. Specifically, EIHP-FastMotion employs an ultra-lightweight DVXplorer Micro (640$\times$480 resolution; 16\,g excluding the lens) to minimize inertia during aggressive dynamic movements, whereas EIHP-Visibility utilizes a DVXplorer Mini (640$\times$480 resolution; 21\,g excluding the lens for the POM housing).
A total of six Xsens IMUs, sampled at 60~Hz, were attached to the head, pelvis, wrists, and ankles. The event camera configuration follows EventEgo3D++~\citep{eventego3d++_2025}, and the IMU sensor placement is the same as in PIP~\citep{PIP_2022}.

\section{Experimental Settings}

\par\addvspace{5pt}
\noindent\textbf{Evaluation Settings.}
For EIHP-FastMotion and EIHP-Visibility, we use three-fold cross-subject evaluation with splits defined at the subject level. The training, validation, and test subjects are disjoint within each fold. The test subjects are also disjoint across the folds.

\par\addvspace{5pt}
\noindent\textbf{Baseline Methods.}
To evaluate our multimodal framework integrating event and IMU data, we compare against representative baseline methods for each input modality.

EventEgo3D++~\citep{eventego3d++_2025} is a recent method for human pose estimation using a monocular fisheye event camera, while E-3DPSM~\citep{E3DPSM_2026} formulates event-based egocentric pose estimation as continuous event-driven state evolution.
EgoWholeMocap~\citep{EgoWholeMocap_2024} is an RGB-based egocentric whole-body motion capture method, which we evaluate using intensity images reconstructed from the event stream with HyperE2VID~\citep{HyperE2VID_2024}. PIP~\citep{PIP_2022} estimates full-body motion from six sparse IMUs by combining a neural kinematics estimator with a physics-aware motion optimizer.

GlobalPose~\citep{GlobalPose_2025} estimates global motion from six IMUs by combining learned motion priors with gravity-aware pose estimation and physics-based contact optimization. PIP and GlobalPose are recent IMU-based methods with publicly available code.

Both PIP and GlobalPose can produce poses with or without the physics-based optimization. On both datasets, the variants without this optimization achieved better performance, and we therefore use them for the baseline comparisons.

To isolate the contribution of each modality within our framework, we report three variants. \textbf{Ours (Event)} retains the proposed Event Encoder and estimates 3D pose from event tokens without IMU input. \textbf{Ours (IMU)} retains the proposed IMU Encoder and estimates 3D pose from six body-worn IMUs without event input. \textbf{Ours (Fusion)} is the full EvEgoIMU model, which processes both streams with their modality-specific encoders and integrates the resulting tokens using joint queries and temporal cross-attention. The three variants are trained and evaluated independently using the same cross-subject splits.

\par\addvspace{5pt}
\noindent\textbf{Implementation Details.}
PIP and our IMU-based models use the measured acceleration and orientation from both datasets.
The measured accelerations and orientations are provided in the world coordinate system.
For EvEgoIMU and Ours (IMU), we use the absolute acceleration and absolute orientation of each selected sensor; each orientation matrix is converted to 6D, producing the 9D per-sensor input defined in Sec.~\ref{subsec:IMUEncoder}. These features are computed independently for the selected sensors and do not use a reference sensor. The datasets do not contain gyroscope measurements. Only for the GlobalPose baseline, whose official input representation requires angular velocity and gravity-related features, we derive angular velocity from consecutive measured orientations and apply its official preprocessing.
The same preprocessing is applied to both datasets and all cross-subject folds.

The Event Encoder uses a 12-layer ViT-RoPE with $D=384$ and produces $N_p=16$ visual tokens per frame. The IMU Encoder uses three Transformer layers with eight attention heads, and the temporal cross-attention module also uses eight heads. The Heatmap Decoder predicts 16 heatmaps at $64\times48$ resolution. The Joint Decoder uses an MLP with a 256-dimensional hidden layer.
The model is trained end-to-end on a single NVIDIA RTX 5090 GPU with a batch size of 27, and converges in approximately 20 hours.
For the EventEgo3D++ baseline in the baseline comparison, the Event Encoder is initialized with weights pre-trained on the synthetic event dataset EE3D-S~\citep{eventego3d++_2025} and then fine-tuned on the corresponding EIHP training data. All other baseline-comparison models are trained from scratch on their corresponding EIHP training data.

We employ the AdamW optimizer~\citep{Loshchilov2019} with a base learning rate of $10^{-4}$.
For event-based inputs, each LNES frame accumulates events over a 33-ms window, matching the setting used for the pretrained model of the existing method. LNES frames are generated every 16.7~ms (60~Hz), so consecutive event windows overlap. The network receives the current frame and the preceding three frames as $T=4$ consecutive 2-channel LNES frames, together with the aligned 60-Hz IMU samples. EgoWholeMocap is an RGB-based method. Therefore, we reconstruct intensity images from the event stream using HyperE2VID and use them as its input. The model estimates a pose at 60~Hz, corresponding to one prediction every 16.7~ms.

The weighting coefficients for loss terms are empirically set as $\lambda_{\text{HM}}=20$, $\lambda_{\text{J3D}}=0.01$, $\lambda_{\text{J2D}}=0.01$, $\lambda_{angle}=1$, and $\lambda_{length}=0.001$ in all experiments.
These hyperparameters, including the learning rate and loss weights, are adopted from the validated settings of the existing baseline methods.

\par\addvspace{5pt}
\noindent\textbf{Evaluation Metrics.}
We evaluate the performance using two standard metrics: mean per joint position error (MPJPE)~\citep{Ionescu2014Human36M} and Procrustes-aligned mean per joint position error (PA-MPJPE)~\citep{kendall1989survey}.
Both metrics are computed in the head-mounted device (HMD)-centered coordinate system, with the HMD serving as the reference origin. For PIP and GlobalPose, poses are evaluated in their respective head-joint coordinate frames.
MPJPE measures the mean Euclidean distance between predicted and ground-truth joint positions.
PA-MPJPE first aligns the predicted pose to the ground truth using Procrustes analysis, removing differences in global translation, rotation, and scale, and then computes MPJPE on the aligned poses.

\section{Experiments and Results}\label{sec:Experiments}

The experiments are organized into three stages. We first compare our method and its single-modality variants with existing methods on EIHP-FastMotion and EIHP-Visibility (Sec.~\ref{sec:comparison}). We then conduct qualitative analysis under occlusion, out-of-frame motion, and challenging illumination (Sec.~\ref{sec:qualitative}). Finally, we examine alternative implementations of the Event Encoder, IMU Encoder, and Temporal Cross-Attention Fusion in a model design study (Sec.~\ref{sec:design}).

\subsection{Comparison with Baseline Methods}
\label{sec:comparison}
We compare our method with the existing event-based methods EventEgo3D++~\citep{eventego3d++_2025} and E-3DPSM~\citep{E3DPSM_2026}, the RGB-based method EgoWholeMocap~\citep{EgoWholeMocap_2024} evaluated with intensity images reconstructed using HyperE2VID~\citep{HyperE2VID_2024}, and the IMU-based methods PIP~\citep{PIP_2022} and GlobalPose~\citep{GlobalPose_2025}. Results on EIHP-FastMotion and EIHP-Visibility are summarized in Tables~\ref{tab:EIHP-FastMotion_cross_subject_results} and~\ref{tab:EIHP-Visibility_cross_subject_results}, respectively. We report MPJPE and PA-MPJPE; the best and second-best results are shown in \textbf{bold} and \underline{underlined}, respectively.

\begin{table*}[t]
    \centering
    \caption{
        Three-fold cross-subject evaluation results on EIHP-FastMotion.
        The best and second-best results are shown in bold and underlined, respectively.
    }
    \label{tab:EIHP-FastMotion_cross_subject_results}
    \resizebox{\textwidth}{!}{
    \begin{tabular}{llcccccccc}
        \toprule
        \multirow{2}{*}{Method}
        & \multirow{2}{*}{Input}
        & \multicolumn{4}{c}{MPJPE $\downarrow$}
        & \multicolumn{4}{c}{PA-MPJPE $\downarrow$} \\
        \cmidrule(lr){3-6}
        \cmidrule(lr){7-10}
        &
        & Fold 1
        & Fold 2
        & Fold 3
        & Mean $\pm$ Std.
        & Fold 1
        & Fold 2
        & Fold 3
        & Mean $\pm$ Std. \\
        \midrule

        \cellcolor{imuyellow}PIP
        & \cellcolor{imuyellow}6 IMUs
        & \cellcolor{imuyellow}268.50
        & \cellcolor{imuyellow}265.57
        & \cellcolor{imuyellow}261.99
        & \cellcolor{imuyellow}265.36 $\pm$ 2.66
        & \cellcolor{imuyellow}96.87
        & \cellcolor{imuyellow}82.13
        & \cellcolor{imuyellow}83.67
        & \cellcolor{imuyellow}87.56 $\pm$ 6.62 \\

        \cellcolor{imuyellow}GlobalPose
        & \cellcolor{imuyellow}6 IMUs
        & \cellcolor{imuyellow}237.86
        & \cellcolor{imuyellow}207.58
        & \cellcolor{imuyellow}223.71
        & \cellcolor{imuyellow}223.05 $\pm$ 12.37
        & \cellcolor{imuyellow}90.15
        & \cellcolor{imuyellow}78.68
        & \cellcolor{imuyellow}79.48
        & \cellcolor{imuyellow}82.77 $\pm$ 5.23 \\

        \cellcolor{imuyellow}Ours (IMU)
        & \cellcolor{imuyellow}6 IMUs
        & \cellcolor{imuyellow}209.17
        & \cellcolor{imuyellow}173.03
        & \cellcolor{imuyellow}186.74
        & \cellcolor{imuyellow}189.64 $\pm$ 14.90
        & \cellcolor{imuyellow}103.32
        & \cellcolor{imuyellow}79.85
        & \cellcolor{imuyellow}78.87
        & \cellcolor{imuyellow}87.35 $\pm$ 11.30 \\

        \cellcolor{rgbred}EgoWholeMocap
        & \cellcolor{rgbred}Intensity images
        & \cellcolor{rgbred}215.27
        & \cellcolor{rgbred}152.01
        & \cellcolor{rgbred}221.30
        & \cellcolor{rgbred}196.20 $\pm$ 31.34
        & \cellcolor{rgbred}84.84
        & \cellcolor{rgbred}82.66
        & \cellcolor{rgbred}85.64
        & \cellcolor{rgbred}84.38 $\pm$ 1.26 \\

        \cellcolor{eventblue}EventEgo3D++
        & \cellcolor{eventblue}Event
        & \cellcolor{eventblue}189.07
        & \cellcolor{eventblue}181.51
        & \cellcolor{eventblue}\textbf{159.12}
        & \cellcolor{eventblue}176.57 $\pm$ 12.72
        & \cellcolor{eventblue}89.22
        & \cellcolor{eventblue}84.82
        & \cellcolor{eventblue}82.75
        & \cellcolor{eventblue}85.60 $\pm$ 2.70 \\

        \cellcolor{eventblue}E-3DPSM
        & \cellcolor{eventblue}Event
        & \cellcolor{eventblue}201.00
        & \cellcolor{eventblue}216.93
        & \cellcolor{eventblue}205.20
        & \cellcolor{eventblue}207.71 $\pm$ 6.74
        & \cellcolor{eventblue}78.86
        & \cellcolor{eventblue}107.87
        & \cellcolor{eventblue}86.24
        & \cellcolor{eventblue}90.99 $\pm$ 12.31 \\

        \cellcolor{eventblue}Ours (Event)
        & \cellcolor{eventblue}Event
        & \cellcolor{eventblue}\underline{188.66}
        & \cellcolor{eventblue}\underline{149.07}
        & \cellcolor{eventblue}189.45
        & \cellcolor{eventblue}\underline{175.73 $\pm$ 18.85}
        & \cellcolor{eventblue}\underline{70.80}
        & \cellcolor{eventblue}\underline{66.62}
        & \cellcolor{eventblue}\underline{72.18}
        & \cellcolor{eventblue}\underline{69.86 $\pm$ 2.37} \\

        \cellcolor{fusiongreen}\textbf{Ours (Fusion)}
        & \cellcolor{fusiongreen}Event + 6 IMUs
        & \cellcolor{fusiongreen}\textbf{173.90}
        & \cellcolor{fusiongreen}\textbf{140.94}
        & \cellcolor{fusiongreen}\underline{170.54}
        & \cellcolor{fusiongreen}\textbf{161.79 $\pm$ 14.81}
        & \cellcolor{fusiongreen}\textbf{53.68}
        & \cellcolor{fusiongreen}\textbf{51.58}
        & \cellcolor{fusiongreen}\textbf{59.56}
        & \cellcolor{fusiongreen}\textbf{54.94 $\pm$ 3.38} \\

        \bottomrule
    \end{tabular}
    }
\end{table*}

\begin{table*}[t]
    \centering
    \caption{
        Three-fold cross-subject evaluation results on EIHP-Visibility.
        The best and second-best results are shown in bold and underlined, respectively.
    }
    \label{tab:EIHP-Visibility_cross_subject_results}
    \resizebox{\textwidth}{!}{
    \begin{tabular}{llcccccccc}
        \toprule
        \multirow{2}{*}{Method}
        & \multirow{2}{*}{Input}
        & \multicolumn{4}{c}{MPJPE $\downarrow$}
        & \multicolumn{4}{c}{PA-MPJPE $\downarrow$} \\
        \cmidrule(lr){3-6}
        \cmidrule(lr){7-10}
        &
        & Fold 1
        & Fold 2
        & Fold 3
        & Mean $\pm$ Std.
        & Fold 1
        & Fold 2
        & Fold 3
        & Mean $\pm$ Std. \\
        \midrule

        \cellcolor{imuyellow}PIP
        & \cellcolor{imuyellow}6 IMUs
        & \cellcolor{imuyellow}252.33
        & \cellcolor{imuyellow}272.21
        & \cellcolor{imuyellow}269.15
        & \cellcolor{imuyellow}264.56 $\pm$ 8.74
        & \cellcolor{imuyellow}94.50
        & \cellcolor{imuyellow}100.96
        & \cellcolor{imuyellow}102.93
        & \cellcolor{imuyellow}99.46 $\pm$ 3.60 \\

        \cellcolor{imuyellow}GlobalPose
        & \cellcolor{imuyellow}6 IMUs
        & \cellcolor{imuyellow}224.59
        & \cellcolor{imuyellow}250.13
        & \cellcolor{imuyellow}236.91
        & \cellcolor{imuyellow}237.21 $\pm$ 10.43
        & \cellcolor{imuyellow}88.52
        & \cellcolor{imuyellow}89.34
        & \cellcolor{imuyellow}99.88
        & \cellcolor{imuyellow}92.58 $\pm$ 5.17 \\

        \cellcolor{imuyellow}Ours (IMU)
        & \cellcolor{imuyellow}6 IMUs
        & \cellcolor{imuyellow}201.43
        & \cellcolor{imuyellow}217.05
        & \cellcolor{imuyellow}232.49
        & \cellcolor{imuyellow}216.99 $\pm$ 12.68
        & \cellcolor{imuyellow}88.73
        & \cellcolor{imuyellow}87.39
        & \cellcolor{imuyellow}102.82
        & \cellcolor{imuyellow}92.98 $\pm$ 6.98 \\

        \cellcolor{rgbred}EgoWholeMocap
        & \cellcolor{rgbred}Intensity images
        & \cellcolor{rgbred}173.03
        & \cellcolor{rgbred}215.44
        & \cellcolor{rgbred}175.26
        & \cellcolor{rgbred}187.91 $\pm$ 19.49
        & \cellcolor{rgbred}95.34
        & \cellcolor{rgbred}103.19
        & \cellcolor{rgbred}98.59
        & \cellcolor{rgbred}99.04 $\pm$ 3.22 \\

        \cellcolor{eventblue}EventEgo3D++
        & \cellcolor{eventblue}Event
        & \cellcolor{eventblue}152.60
        & \cellcolor{eventblue}148.07
        & \cellcolor{eventblue}171.31
        & \cellcolor{eventblue}157.33 $\pm$ 10.06
        & \cellcolor{eventblue}90.96
        & \cellcolor{eventblue}91.42
        & \cellcolor{eventblue}101.85
        & \cellcolor{eventblue}94.74 $\pm$ 5.03 \\

        \cellcolor{eventblue}E-3DPSM
        & \cellcolor{eventblue}Event
        & \cellcolor{eventblue}171.84
        & \cellcolor{eventblue}162.88
        & \cellcolor{eventblue}164.70
        & \cellcolor{eventblue}166.47 $\pm$ 3.87
        & \cellcolor{eventblue}93.02
        & \cellcolor{eventblue}92.41
        & \cellcolor{eventblue}95.15
        & \cellcolor{eventblue}93.52 $\pm$ 1.17 \\

        \cellcolor{eventblue}Ours (Event)
        & \cellcolor{eventblue}Event
        & \cellcolor{eventblue}\underline{116.25}
        & \cellcolor{eventblue}\underline{116.48}
        & \cellcolor{eventblue}\underline{134.58}
        & \cellcolor{eventblue}\underline{122.44 $\pm$ 8.59}
        & \cellcolor{eventblue}\underline{66.75}
        & \cellcolor{eventblue}\underline{73.81}
        & \cellcolor{eventblue}\underline{81.91}
        & \cellcolor{eventblue}\underline{74.16 $\pm$ 6.19} \\

        \cellcolor{fusiongreen}\textbf{Ours (Fusion)}
        & \cellcolor{fusiongreen}Event + 6 IMUs
        & \cellcolor{fusiongreen}\textbf{111.19}
        & \cellcolor{fusiongreen}\textbf{114.93}
        & \cellcolor{fusiongreen}\textbf{130.28}
        & \cellcolor{fusiongreen}\textbf{118.80 $\pm$ 8.26}
        & \cellcolor{fusiongreen}\textbf{62.09}
        & \cellcolor{fusiongreen}\textbf{66.99}
        & \cellcolor{fusiongreen}\textbf{77.25}
        & \cellcolor{fusiongreen}\textbf{68.78 $\pm$ 6.31} \\

        \bottomrule
    \end{tabular}
    }
\end{table*}

Across the three cross-subject folds, Ours (Fusion) achieves 161.79~$\pm$~14.81~mm MPJPE and 54.94~$\pm$~3.38~mm PA-MPJPE on EIHP-FastMotion, and 118.80~$\pm$~8.26~mm and 68.78~$\pm$~6.31~mm, respectively, on EIHP-Visibility. The proposed method achieves the lowest MPJPE and PA-MPJPE on both datasets. Compared with EventEgo3D++, the strongest prior method in terms of MPJPE, Ours (Fusion) reduces MPJPE from 176.57 to 161.79~mm on EIHP-FastMotion and from 157.33 to 118.80~mm on EIHP-Visibility, corresponding to relative improvements of 8.4\% and 24.5\%, respectively. For PA-MPJPE, the proposed method improves upon the best prior result on each dataset by 33.6\% on EIHP-FastMotion, relative to the 82.77~mm obtained by GlobalPose, and by 25.7\% on EIHP-Visibility, relative to the 92.58~mm obtained by GlobalPose.

Comparisons among our model variants further clarify the source of these gains. Adding the IMU stream to Ours (Event) reduces MPJPE by 7.9\% on EIHP-FastMotion, from 175.73 to 161.79~mm, and by 3.0\% on EIHP-Visibility, from 122.44 to 118.80~mm. The corresponding reductions in PA-MPJPE are 21.4\% and 7.3\%. Relative to Ours (IMU), the fusion model reduces MPJPE by 14.7\% on EIHP-FastMotion and 45.3\% on EIHP-Visibility. Improvements in the modality-specific encoders also contribute to the overall performance: Ours (Event) reduces MPJPE relative to EventEgo3D++ by 0.5\% on EIHP-FastMotion and 22.2\% on EIHP-Visibility, while Ours (IMU) improves upon PIP by 28.5\% and 18.0\%, respectively. The large margin over the IMU-only variant on EIHP-Visibility indicates that event observations remain the primary source of pose information in its challenging scenes. At the same time, the consistent improvement over the event-only variant demonstrates that inertial measurements resolve residual ambiguities when relevant body parts are occluded or outside the camera view. Thus, the two modalities make complementary contributions to the final estimate.

\begin{table*}[t]
\centering
\caption{Action-wise MPJPE and PA-MPJPE (mm), averaged over the three cross-subject folds. Mean values are reported; each method is shown in two rows, with actions arranged as columns.}
\label{tab:action_wise_main_results}
\setlength{\tabcolsep}{2.5pt}
\small
\let\tablefourmultirow\multirow
\renewcommand{\multirow}[3]{\tablefourmultirow[t]{#1}{#2}{#3}}
\resizebox{\textwidth}{!}{%
\begin{tabular}{ll*{10}{>{\centering\arraybackslash}p{1.28cm}}}
\toprule
\multicolumn{12}{c}{\textbf{EIHP-FastMotion}} \\
\midrule
\multicolumn{1}{c}{\textbf{Category}} & & \multicolumn{3}{c}{Daily} & \multicolumn{7}{c}{Fast \& Dynamic} \\
\cmidrule(lr){3-5} \cmidrule(lr){6-12}
\textbf{Method} & \textbf{Metric} & \textbf{Walk} & \textbf{Crouch} & \makecell[c]{\textbf{Inter.}\\\textbf{env.}} & \makecell[c]{\textbf{Push-}\\\textbf{up}} & \textbf{Boxing} & \textbf{Kick} & \textbf{Dance} & \textbf{Crawl} & \textbf{Sports} & \textbf{Jump} \\
\midrule
\rowcolor{imuyellow}\multirow{2}{*}{\cellcolor{imuyellow}PIP} & MPJPE & 311.31 & 235.01 & 298.54 & 269.23 & 231.53 & 258.17 & 286.04 & 233.40 & 273.99 & 251.00 \\
\rowcolor{imuyellow} & PA-MPJPE & 60.48 & 97.19 & 99.46 & 83.12 & 90.65 & 99.05 & 99.08 & 83.07 & 92.36 & 62.77 \\
\rowcolor{imuyellow}\multirow{2}{*}{\cellcolor{imuyellow}GlobalPose} & MPJPE & 213.85 & 190.81 & 253.83 & 237.73 & 205.80 & 221.42 & 233.15 & 198.20 & 234.97 & 214.07 \\
\rowcolor{imuyellow} & PA-MPJPE & 55.75 & 83.20 & 101.51 & 82.20 & 85.60 & 90.40 & 95.70 & 73.67 & 86.52 & 63.66 \\
\rowcolor{imuyellow}\multirow{2}{*}{\cellcolor{imuyellow}Ours (IMU)} & MPJPE & \underline{159.78} & 183.78 & 202.09 & 187.97 & 200.71 & 198.66 & 204.38 & 171.22 & 190.78 & 149.28 \\
\rowcolor{imuyellow} & PA-MPJPE & 71.82 & 83.13 & 84.81 & 90.15 & 102.06 & 104.32 & 97.18 & 81.90 & 83.63 & \underline{51.27} \\
\rowcolor{rgbred}\multirow{2}{*}{\cellcolor{rgbred}EgoWholeMocap} & MPJPE & 180.49 & 177.77 & 211.93 & 197.25 & 201.79 & 197.33 & 205.42 & 172.66 & 202.10 & 187.11 \\
\rowcolor{rgbred} & PA-MPJPE & 61.51 & 77.90 & 79.80 & 92.54 & 91.47 & 95.19 & 94.96 & 78.65 & 85.06 & 64.84 \\
\rowcolor{eventblue}\multirow{2}{*}{\cellcolor{eventblue}EventEgo3D++} & MPJPE & \textbf{158.98} & 168.87 & \textbf{167.09} & \underline{178.56} & \underline{174.51} & 175.42 & \underline{166.69} & 182.90 & 188.60 & 180.65 \\
\rowcolor{eventblue} & PA-MPJPE & 73.75 & 81.94 & 84.61 & 84.51 & 81.49 & 85.11 & 85.81 & 93.20 & 91.07 & 85.41 \\
\rowcolor{eventblue}\multirow{2}{*}{\cellcolor{eventblue}E-3DPSM} & MPJPE & 205.48 & 205.90 & 234.11 & 201.49 & 196.35 & 202.61 & 209.38 & 203.96 & 208.34 & 172.37 \\
\rowcolor{eventblue} & PA-MPJPE & 76.37 & 92.66 & 83.49 & 90.64 & 96.47 & 98.83 & 103.54 & 89.21 & 88.61 & 65.96 \\
\rowcolor{eventblue}\multirow{2}{*}{\cellcolor{eventblue}Ours (Event)} & MPJPE & 173.42 & \underline{167.26} & 189.50 & 182.04 & 180.40 & \underline{174.73} & 176.01 & \underline{147.25} & \underline{181.11} & \underline{142.51} \\
\rowcolor{eventblue} & PA-MPJPE & \underline{52.47} & \underline{63.41} & \underline{63.33} & \underline{70.34} & \underline{74.03} & \underline{74.50} & \underline{81.38} & \underline{66.09} & \underline{71.37} & 52.26 \\
\rowcolor{fusiongreen}\multirow{2}{*}{\cellcolor{fusiongreen}Ours (Fusion)} & MPJPE & 167.16 & \textbf{156.99} & \underline{178.37} & \textbf{160.32} & \textbf{160.13} & \textbf{159.32} & \textbf{162.38} & \textbf{140.73} & \textbf{165.97} & \textbf{129.55} \\
\rowcolor{fusiongreen} & PA-MPJPE & \textbf{41.86} & \textbf{55.94} & \textbf{54.06} & \textbf{48.26} & \textbf{55.46} & \textbf{58.90} & \textbf{64.97} & \textbf{54.72} & \textbf{55.19} & \textbf{40.05} \\
\midrule
\multicolumn{12}{c}{\textbf{EIHP-Visibility}} \\
\midrule
\multicolumn{1}{c}{\textbf{Category}} & & \multicolumn{4}{c}{Occlusion} & \multicolumn{4}{c}{Out-of-frame motion} & \multicolumn{2}{c}{Head/camera motion} \\
\cmidrule(lr){3-6} \cmidrule(lr){7-10} \cmidrule(lr){11-12}
\textbf{Method} & \textbf{Metric} & \textbf{Carry} & \makecell[c]{\textbf{Fan}\\\textbf{Walk}} & \makecell[c]{\textbf{Laptop}\\\textbf{Walk}} & \makecell[c]{\textbf{Leg}\\\textbf{Move}} & \makecell[c]{\textbf{Back}\\\textbf{Kick}} & \makecell[c]{\textbf{Clap}\\\textbf{Behind}} & \raisebox{-0.48\baselineskip}{\makebox[1.28cm][c]{\shortstack[c]{\textbf{Clap}\\\textbf{Overhead}}}} & \makecell[c]{\textbf{Free}\\\textbf{Clap}} & \makecell[c]{\textbf{Head}\\\textbf{Nod}} & \makecell[c]{\textbf{Head}\\\textbf{Tilt}} \\
\midrule
\rowcolor{imuyellow}\multirow{2}{*}{\cellcolor{imuyellow}PIP} & MPJPE & 217.98 & 218.82 & 221.50 & 276.67 & 246.57 & 230.73 & 250.89 & 242.29 & 397.11 & 366.35 \\
\rowcolor{imuyellow} & PA-MPJPE & 83.70 & 88.97 & 82.13 & 118.37 & 96.15 & 115.05 & 141.97 & 126.87 & 93.05 & 88.78 \\
\rowcolor{imuyellow}\multirow{2}{*}{\cellcolor{imuyellow}GlobalPose} & MPJPE & 207.55 & 195.36 & 218.72 & 264.32 & 220.66 & 219.95 & 232.40 & 238.06 & 271.45 & 317.70 \\
\rowcolor{imuyellow} & PA-MPJPE & 77.60 & 78.35 & \underline{74.42} & 122.30 & 94.69 & 103.18 & 122.10 & 116.62 & 90.35 & 80.85 \\
\rowcolor{imuyellow}\multirow{2}{*}{\cellcolor{imuyellow}Ours (IMU)} & MPJPE & 193.04 & 197.12 & 204.85 & 272.96 & 204.46 & 221.07 & 205.36 & 242.47 & 215.26 & 231.95 \\
\rowcolor{imuyellow} & PA-MPJPE & 77.96 & 87.86 & 83.23 & 110.82 & 88.27 & 101.91 & 116.70 & 115.85 & 92.23 & 81.26 \\
\rowcolor{rgbred}\multirow{2}{*}{\cellcolor{rgbred}EgoWholeMocap} & MPJPE & 167.90 & 164.78 & 176.88 & 201.11 & 153.68 & 177.31 & 204.16 & 196.51 & 243.27 & 213.91 \\
\rowcolor{rgbred} & PA-MPJPE & 82.79 & 86.59 & 88.83 & 98.56 & 96.60 & 105.72 & 154.65 & 118.73 & 96.57 & 88.59 \\
\rowcolor{eventblue}\multirow{2}{*}{\cellcolor{eventblue}EventEgo3D++} & MPJPE & 139.11 & 142.99 & 144.32 & 182.67 & 139.81 & 153.57 & 171.82 & 163.08 & 171.71 & 172.74 \\
\rowcolor{eventblue} & PA-MPJPE & 79.47 & 85.57 & 85.28 & 98.91 & 93.41 & 101.16 & 130.48 & 107.14 & 93.64 & 85.71 \\
\rowcolor{eventblue}\multirow{2}{*}{\cellcolor{eventblue}E-3DPSM} & MPJPE & 149.62 & 143.42 & 150.92 & 216.09 & 149.47 & 154.03 & 175.33 & 174.07 & 186.25 & 183.74 \\
\rowcolor{eventblue} & PA-MPJPE & 78.17 & 82.53 & 83.33 & 101.86 & 92.71 & 98.05 & 119.32 & 111.74 & 93.12 & 84.27 \\
\rowcolor{eventblue}\multirow{2}{*}{\cellcolor{eventblue}Ours (Event)} & MPJPE & \underline{113.28} & \underline{114.83} & \underline{119.51} & \textbf{151.79} & \underline{113.34} & \underline{118.28} & \underline{118.85} & \underline{124.63} & \underline{132.98} & \underline{130.96} \\
\rowcolor{eventblue} & PA-MPJPE & \underline{65.35} & \underline{67.03} & 75.10 & \underline{85.53} & \underline{76.36} & \underline{73.83} & \underline{76.64} & \underline{80.21} & \underline{76.97} & \underline{72.54} \\
\rowcolor{fusiongreen}\multirow{2}{*}{\cellcolor{fusiongreen}Ours (Fusion)} & MPJPE & \textbf{110.34} & \textbf{110.27} & \textbf{113.53} & \underline{152.69} & \textbf{105.68} & \textbf{116.48} & \textbf{117.74} & \textbf{121.95} & \textbf{129.77} & \textbf{126.80} \\
\rowcolor{fusiongreen} & PA-MPJPE & \textbf{61.71} & \textbf{61.63} & \textbf{68.05} & \textbf{81.27} & \textbf{66.19} & \textbf{70.97} & \textbf{74.63} & \textbf{77.33} & \textbf{72.08} & \textbf{66.41} \\
\bottomrule
\end{tabular}%
}
\let\multirow\tablefourmultirow
\end{table*}

\noindent\textbf{Action-wise Analysis.}
Table~\ref{tab:action_wise_main_results} shows that the proposed event--inertial fusion provides particularly large gains for challenging motions involving rapid movement, severe occlusion, out-of-frame body parts, and strong head-induced camera motion. On EIHP-FastMotion, Ours (Fusion) reduces the MPJPE for Jump from 172.37~mm with E-3DPSM to 129.55~mm, corresponding to a 24.8\% reduction. For Crawl, the MPJPE decreases from 182.90~mm with EventEgo3D++ to 140.73~mm, yielding a 23.1\% reduction.

This trend is even more pronounced on EIHP-Visibility, where several of the most challenging actions exhibit substantial improvements over EventEgo3D++. For Clap Overhead, Ours (Fusion) reduces MPJPE from 171.82 to 117.74~mm (31.5\%) and PA-MPJPE from 130.48 to 74.63~mm (42.8\%). For Free Clap, the corresponding errors decrease from 163.08 to 121.95~mm (25.2\%) and from 107.14 to 77.33~mm (27.8\%), respectively. These actions frequently move the arms outside the camera's field of view, making pose estimation difficult from visual observations alone.

A similar advantage is observed under severe occlusion. For Fan Walk, MPJPE decreases from 142.99 to 110.27~mm (22.9\%), while PA-MPJPE decreases from 85.57 to 61.63~mm (28.0\%). In this action, the handheld fan occludes a large portion of the body below the neck, while its motion also introduces substantial changes in the event representation. Consequently, reliable visual cues for the underlying body motion become limited.

The proposed fusion is also effective under strong head and camera motion. For Head Tilt, MPJPE decreases from 172.74 to 126.80~mm (26.6\%), and PA-MPJPE decreases from 85.71 to 66.41~mm (22.5\%). Large head movements can shift body parts outside the field of view and simultaneously induce complex event patterns caused by camera motion.

Overall, these results indicate that the benefits of event--inertial fusion are particularly pronounced in the most challenging sequences. When visual observations become unreliable because of occlusion, out-of-frame motion, or camera-induced event noise, the complementary inertial measurements provide additional motion cues that enable more robust pose estimation.

\begin{figure*}[!t]
    \centering\includegraphics[width=\textwidth,height=1.0\textheight,keepaspectratio]{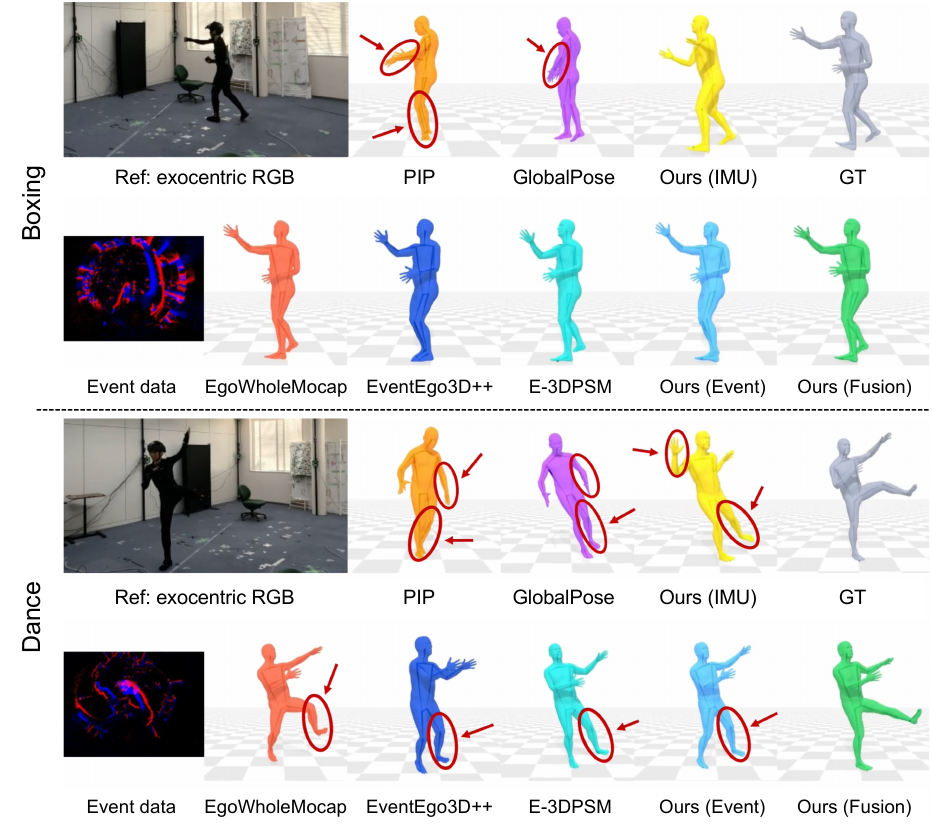}
    \caption{Qualitative comparison on Boxing and Dance sequences from EIHP-FastMotion. Ours (Fusion) more accurately recovers the hand and foot positions during fast and complex motions. Arrows and circles indicate representative errors.}
    \label{fig:result_fastmotion}
\end{figure*}

\begin{figure*}[!t]
    \centering\includegraphics[width=\textwidth,height=1.0\textheight,keepaspectratio]{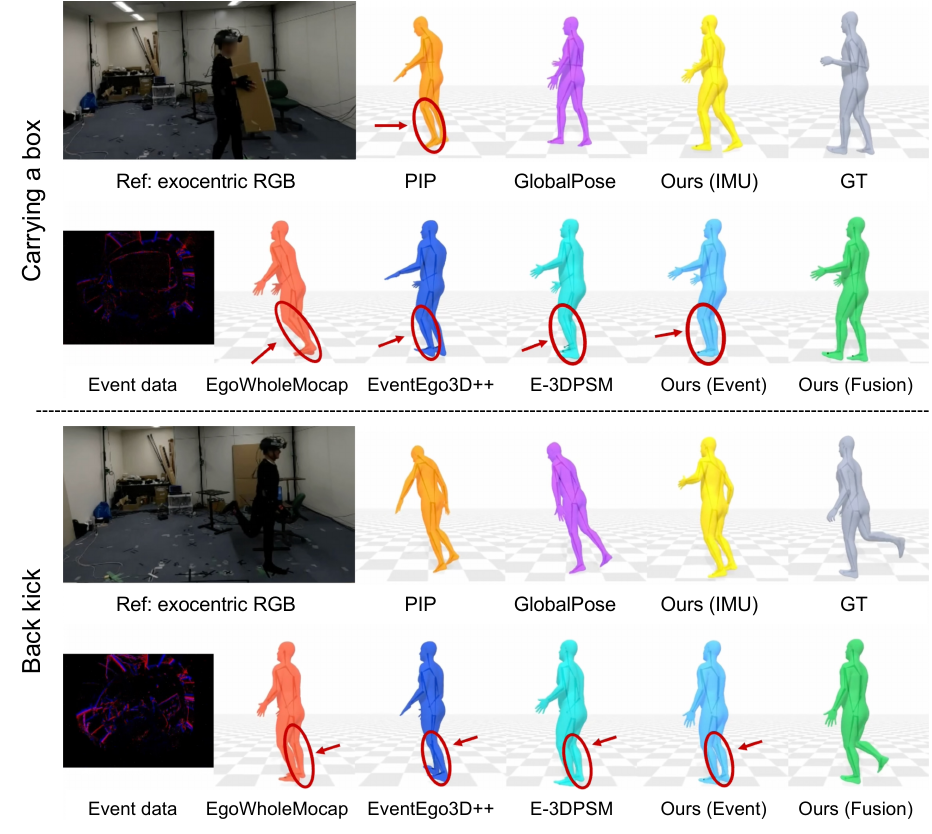}
    \caption{Qualitative comparison on Carrying a box and Back kick sequences from EIHP-Visibility. IMU-based methods better capture lower-body motion when the legs are occluded or outside the event camera's field of view. Arrows and circles indicate representative errors.}
    \label{fig:result_visibility}
\end{figure*}

\subsection{Qualitative Analysis}
\label{sec:qualitative}
Beyond aggregate metrics, we qualitatively evaluate representative fast and complex motions in EIHP-FastMotion and occluded or out-of-frame lower-body motions in EIHP-Visibility.

Figure~\ref{fig:result_fastmotion} presents Boxing and Dance examples from EIHP-FastMotion. In Boxing, the existing IMU-only methods PIP and GlobalPose do not accurately recover the hand and foot positions during the rapid motion. One possible explanation is that their recurrent temporal models cannot extract sufficient pose information from the sparse inertial signals over such fast motion. In contrast, Ours (Fusion) produces hand and foot positions that are closer to the ground truth.

The Dance example contains complex articulation, including hand rotation and simultaneous leg motion. Ours (Fusion) more accurately recovers both the hand and foot positions than the single-modality methods. The IMUs provide motion cues for the legs, which are difficult to observe from the head-mounted camera, while the event stream supplies spatial evidence for uninstrumented body parts that cannot be localized from the sparse IMUs alone.

Figure~\ref{fig:result_visibility} shows Carrying a box and Back kick examples from EIHP-Visibility. In Carrying a box, the box occludes the legs, and the camera-only methods fail to estimate their positions accurately. The IMU-based methods generally capture the lower-body motion, although PIP occasionally misses the precise leg position and produces a more generic lower-body pose. Ours (Fusion) combines the inertial cues with the remaining visual evidence to recover a pose closer to the ground truth.

In Back kick, the raised leg moves outside the camera's field of view, preventing the camera-only methods from recovering the backward leg motion. Although the estimated lifting amplitude varies across the IMU-based methods, they respond to the motion and reproduce the raised-heel configuration. Ours (Fusion) most closely matches the ground-truth leg position by combining the out-of-view motion cue from the IMUs with the event observations.

\begin{table*}[t]
\centering
\caption{Model design study on EIHP-FastMotion and EIHP-Visibility. Check marks identify the component replaced from the full model, and the substitute column specifies the corresponding replacement. Both datasets report results on the first cross-subject fold. The dataset columns are placed adjacent to facilitate comparison.}
\label{tab:model_design_main}
\setlength{\tabcolsep}{2pt}
\scriptsize
\resizebox{\textwidth}{!}{%
\begin{tabular}{l|ccc|l|cc|cc}
\toprule
\multirow{2}{*}{Variant} & \multicolumn{3}{c|}{Replaced component} & \multirow{2}{*}{\makecell[c]{Replacement\\architecture}} & \multicolumn{2}{c|}{EIHP-FastMotion} & \multicolumn{2}{c}{EIHP-Visibility} \\
\cmidrule(lr){2-4} \cmidrule(lr){6-7} \cmidrule(lr){8-9}
& Event & IMU & Fusion & & MPJPE $\downarrow$ & PA-MPJPE $\downarrow$ & MPJPE $\downarrow$ & PA-MPJPE $\downarrow$ \\
\midrule
Ours (Fusion) w/o Event Enc. & \checkmark & -- & -- & CNN (Blaze blocks) & 176.12 & 68.26 & 129.38 & 66.02 \\
Ours (Fusion) w/o IMU Enc. & -- & \checkmark & -- & LSTM (PIP-style) & 183.28 & 71.47 & 115.46 & 65.43 \\
Ours (Fusion) w/o Cross-Attn. & -- & -- & \checkmark & MLP & 186.15 & 68.83 & 122.71 & 65.46 \\
\textbf{Ours (Fusion, full)} & -- & -- & -- & -- & \textbf{173.90} & \textbf{53.68} & \textbf{111.19} & \textbf{62.09} \\
\bottomrule
\end{tabular}
}
\end{table*}

\subsection{Model Design Study}
\label{sec:design}

\noindent\textbf{Experimental Setup.}
Starting from Ours (Fusion), we separately replace the Event Encoder, IMU Encoder, and cross-attention fusion module while retaining the remaining components. The Event Encoder is replaced with Blaze blocks~\citep{blazepose_2020}, the convolutional neural network (CNN) used in EventEgo3D++. The IMU Encoder is replaced with a PIP-style single-layer unidirectional LSTM, allowing us to assess whether the proposed IMU tokenization is more effective than a conventional recurrent representation. For the fusion variant, event and IMU tokens are mean-pooled over their token dimensions, concatenated at each timestep, and passed through an MLP implemented as a linear projection followed by layer normalization. All variants are trained from scratch on the target data.

\noindent\textbf{Result.}
The model design results are reported in Table~\ref{tab:model_design_main}. On the first cross-subject fold of EIHP-Visibility, the full model achieves 111.19~mm MPJPE and 62.09~mm PA-MPJPE, compared with 129.38~mm and 66.02~mm when the Event Encoder is replaced, 115.46~mm and 65.43~mm when the IMU Encoder is replaced with the PIP-style LSTM, and 122.71~mm and 65.46~mm when the cross-attention fusion is replaced. Replacing the IMU Encoder therefore increases MPJPE and PA-MPJPE by 4.27~mm and 3.34~mm relative to the full model on EIHP-Visibility. On EIHP-FastMotion, the full model achieves 173.90~mm MPJPE and 53.68~mm PA-MPJPE, compared with 176.12~mm and 68.26~mm when the Event Encoder is replaced, 183.28~mm and 71.47~mm when the IMU Encoder is replaced, and 186.15~mm and 68.83~mm when the cross-attention fusion is replaced. Replacing the IMU Encoder therefore increases MPJPE and PA-MPJPE by 9.38~mm and 17.79~mm on EIHP-FastMotion. These consistent degradations show that the proposed IMU Encoder provides a more effective representation for multimodal fusion than the recurrent replacement. Together with the other design comparisons, the results confirm the importance of expressive modality-specific representations and cross-attention-based fusion.

\subsection{Discussion}

Event and IMU signals provide complementary benefits across different motion phases. During rapid actions such as throwing and boxing, event data captures detailed arm trajectories, whereas IMUs supply critical motion cues when visual tracking becomes unreliable. Similarly, on the EIHP-Visibility dataset, inertial measurements help constrain joints obscured by self-occlusion or positioned outside the camera frame. The proposed fusion model effectively leverages these complementary observations, compensating for scenarios where either single modality is incomplete.

Despite these strengths, several challenges persist. The peak velocities in throwing and boxing can still induce pose estimation errors. Additionally, head-induced camera motion and severe self-occlusion create ambiguity when associating observed event changes with specific body joints. In low-light environments, degraded visual structure reduces overall accuracy unless supported by informative inertial cues. Multimodal fusion substantially improves pose robustness, yet extreme combinations of rapid motion, occlusion, and limited visibility continue to present inherent ambiguity.

We also note several technical limitations in the current system. First, the Transformer-based architecture incurs notable computational overhead, presenting a challenge for real-time deployment on edge devices. Second, following the framework of EventEgo3D++~\citep{eventego3d++_2025}, predicted poses are expressed in an HMD-centered coordinate system. Estimating global poses in world coordinates using IMU signals remains an important direction for future research, alongside addressing higher sampling frequencies and asynchronous rates across sensors.

Finally, both datasets were recorded in a controlled indoor motion-capture environment and use different event-camera hardware and calibration. Evaluation in additional environments, with broader subject diversity and a harmonized cross-device protocol, remains necessary.

\section{Conclusion}
The presented EvEgoIMU approach combines a body-facing monocular event camera with sparse body-worn IMUs for egocentric 3D full-body pose estimation.
Experiments on the two real-world datasets show that the synchronised event and inertial modalities provide complementary cues, resulting in lower MPJPE than the single-modality methods re-trained and evaluated on our datasets.
EIHP-FastMotion follows the setup used in prior event-based work for direct comparison, while EIHP-Visibility focuses exclusively on more challenging scenes involving self-occlusion, out-of-frame motion, and challenging illumination to expose the value of IMU integration.
Across both datasets, EvEgoIMU achieves the lowest MPJPE among the event-only, intensity-image-based, and IMU-only baselines. On EIHP-Visibility, its MPJPE is 38.53~mm lower than that of EventEgo3D++, corresponding to a relative reduction of 24.5\%. It also achieves the lowest PA-MPJPE on both datasets.
Our model design studies further highlight that expressive event features and cross-attention fusion are central to this performance. On the first cross-subject fold of EIHP-Visibility, cross-attention fusion reduces MPJPE from 122.71~mm with MLP fusion to 111.19~mm, corresponding to a relative reduction of 9.4\%, while IMUs mitigate out-of-frame ambiguities.
We believe combining event streams with other high-speed data modalities for dynamic 3D reconstruction offers potential worth further investigation in the context of other computer vision problems.

\appendix

\begin{table*}[!t]
    \centering
    \caption{Action label statistics for EIHP-FastMotion.}
    \label{tab:action_label_stats}
    \setlength{\tabcolsep}{4pt}
    \footnotesize
    \resizebox{\textwidth}{!}{%
    \begin{tabular}{lccccccccccc}
        \toprule
        \textbf{Category} & \multicolumn{3}{c}{Daily} & \multicolumn{7}{c}{Fast \& Dynamic} & \\
        \cmidrule(lr){2-4} \cmidrule(lr){5-11}
        \textbf{Action} & Walk & Crouch & \shortstack{Inter.\\env.} & Push-up & Boxing & Kick & Dance & Crawl & Sports & Jump & \textbf{Total} \\
        \midrule
        \textbf{Frames} & 59,605 & 40,312 & 54,383 & 41,851 & 58,237 & 58,428 & 55,629 & 43,305 & 211,909 & 60,879 & \textbf{684,538} \\
        \textbf{Time (m:s)} & 16:33 & 11:12 & 15:06 & 11:38 & 16:11 & 16:14 & 15:27 & 12:02 & 58:52 & 16:55 & \textbf{190:09} \\
        \bottomrule
    \end{tabular}%
    }
\end{table*}

\begin{table*}[!t]
    \centering
    \caption{Action categories, target challenges, and label statistics for EIHP-Visibility.}
    \label{tab:action_label_stats_v2}
    \setlength{\tabcolsep}{4pt}
    \footnotesize
    \resizebox{\textwidth}{!}{%
    \begin{tabular}{lccccccccccc}
        \toprule
        \textbf{Category} & \multicolumn{4}{c}{Occlusion} & \multicolumn{4}{c}{Out-of-frame motion} & \multicolumn{2}{c}{Head/camera motion} & \\
        \cmidrule(lr){2-5} \cmidrule(lr){6-9} \cmidrule(lr){10-11}
        \textbf{Action} & Carry & \shortstack{Fan\\Walk} & \shortstack{Laptop\\Walk} & \shortstack{Leg\\Move} & \shortstack{Back\\Kick} & \shortstack{Clap\\Behind} & \shortstack{Clap\\Overhead} & \shortstack{Free\\Clap} & \shortstack{Head\\Nod} & \shortstack{Head\\Tilt} & \textbf{Total} \\
        \midrule
        \textbf{Frames} & 56,622 & 33,021 & 50,224 & 37,744 & 36,080 & 37,441 & 32,011 & 30,503 & 33,811 & 30,812 & \textbf{378,269} \\
        \textbf{Time (m:s)} & 15:44 & 9:10 & 13:57 & 10:29 & 10:01 & 10:24 & 8:54 & 8:28 & 9:24 & 8:34 & \textbf{105:04} \\
        \bottomrule
    \end{tabular}%
    }
\end{table*}

\begin{figure*}[!t]
    \centering
    \includegraphics[width=\textwidth,height=0.85\textheight,keepaspectratio]{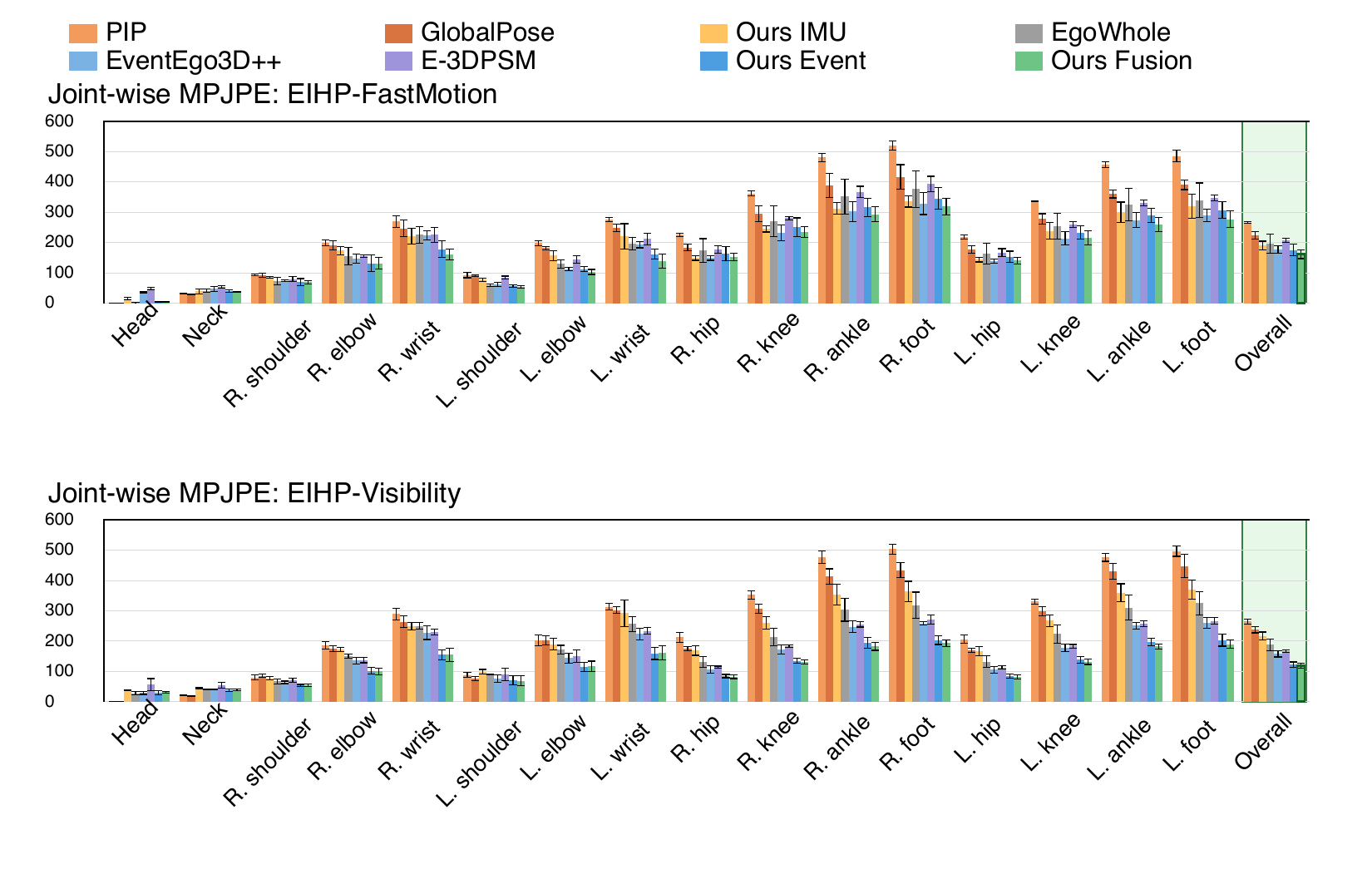}
    \vspace{-20pt}
    \caption{Joint-wise MPJPE on EIHP-FastMotion (top) and EIHP-Visibility (bottom). Bars show three-fold cross-subject means, and black error bars indicate population standard deviations. The final, pale-green category in each panel reports the overall MPJPE, with the dark-green outline highlighting Ours (Fusion).}
    \label{fig:joint_results}
\end{figure*}

\section{Dataset and Performance Details}
\label{sec:appendix_dataset_performance}

\par\addvspace{5pt}
\noindent\textbf{Dataset Composition.}
Tables~\ref{tab:action_label_stats} and~\ref{tab:action_label_stats_v2} reveal different recording distributions across the two datasets. In EIHP-FastMotion, fast and dynamic actions account for 530,238 frames (77.5\%), while daily actions account for 154,300 frames (22.5\%). Sports alone contributes 211,909 frames, or 31.0\% of the dataset, whereas each remaining action contains between 40,312 and 60,879 frames. EIHP-Visibility is more evenly distributed across individual actions, which range from 30,503 to 56,622 frames. Grouped by the target challenge, occlusion accounts for 177,611 frames (47.0\%), out-of-frame motion for 136,035 frames (36.0\%), and head-induced camera motion for 64,623 frames (17.1\%). Thus, EIHP-FastMotion allocates most of its recordings to fast and dynamic actions, while EIHP-Visibility allocates most of its recordings to occlusion and out-of-frame motion.

\begin{table*}[!t]
\centering
\caption{Lighting-condition results on EIHP-Visibility. Values are MPJPE and PA-MPJPE in millimeters, reported as mean $\pm$ population standard deviation over the three cross-subject folds. The best result in each lighting condition is shown in bold.}
\label{tab:lighting_results}
\setlength{\tabcolsep}{3pt}
\scriptsize
\resizebox{\textwidth}{!}{%
\begin{tabular}{lcccccc}
\toprule
\multirow{2}{*}{\textbf{Method}} & \multicolumn{2}{c}{\textbf{Bright}} & \multicolumn{2}{c}{\textbf{Somewhat dark}} & \multicolumn{2}{c}{\textbf{Dark}} \\
\cmidrule(lr){2-3} \cmidrule(lr){4-5} \cmidrule(lr){6-7}
& MPJPE $\downarrow$ & PA-MPJPE $\downarrow$ & MPJPE $\downarrow$ & PA-MPJPE $\downarrow$ & MPJPE $\downarrow$ & PA-MPJPE $\downarrow$ \\
\midrule
\rowcolor{imuyellow}
PIP & 241.42 $\pm$ 10.68 & 102.14 $\pm$ 3.87 & 280.52 $\pm$ 19.56 & 96.77 $\pm$ 9.46 & 262.75 $\pm$ 27.13 & 88.62 $\pm$ 2.70 \\
\rowcolor{imuyellow}
GlobalPose & 230.04 $\pm$ 15.03 & 100.06 $\pm$ 6.68 & 245.32 $\pm$ 16.71 & 87.29 $\pm$ 6.41 & 252.20 $\pm$ 30.87 & 79.01 $\pm$ 2.17 \\
\rowcolor{imuyellow}
Ours (IMU) & 236.90 $\pm$ 25.68 & 99.64 $\pm$ 8.96 & 208.06 $\pm$ 19.86 & 86.89 $\pm$ 1.53 & 213.34 $\pm$ 24.64 & 83.17 $\pm$ 0.89 \\
\rowcolor{rgbred}
EgoWholeMocap & 177.28 $\pm$ 6.81 & 96.01 $\pm$ 3.78 & 171.54 $\pm$ 2.43 & 97.04 $\pm$ 2.08 & 224.02 $\pm$ 54.84 & 103.93 $\pm$ 8.99 \\
\rowcolor{eventblue}
EventEgo3D++ & 159.36 $\pm$ 12.03 & 95.48 $\pm$ 8.25 & 149.83 $\pm$ 9.92 & 91.49 $\pm$ 1.91 & 169.91 $\pm$ 4.29 & 92.46 $\pm$ 4.53 \\
\rowcolor{eventblue}
E-3DPSM & 166.87 $\pm$ 8.76 & 93.64 $\pm$ 4.37 & 157.50 $\pm$ 2.22 & 91.15 $\pm$ 0.54 & 179.65 $\pm$ 18.18 & 90.20 $\pm$ 5.93 \\
\rowcolor{eventblue}
Ours (Event) & 122.83 $\pm$ 11.56 & 72.59 $\pm$ 7.53 & 115.79 $\pm$ 7.99 & 73.43 $\pm$ 5.16 & 143.43 $\pm$ 6.23 & 81.35 $\pm$ 3.36 \\
\rowcolor{fusiongreen}
\textbf{Ours (Fusion)} & \textbf{119.03 $\pm$ 12.42} & \textbf{68.74 $\pm$ 8.92} & \textbf{111.69 $\pm$ 5.70} & \textbf{66.35 $\pm$ 3.52} & \textbf{140.03 $\pm$ 7.09} & \textbf{73.30 $\pm$ 1.81} \\
\bottomrule
\end{tabular}
}%
\end{table*}

\par\addvspace{5pt}
\noindent\textbf{Detailed Experimental Results.}
Figure~\ref{fig:joint_results} compares joint-wise performance across the proposed variants and principal baselines, including the population standard deviations of the three-fold cross-subject results.

The joint-wise comparisons show that errors generally increase toward distal joints. Wrists are less accurate than shoulders and elbows, while ankles and feet have the largest errors among the lower-body joints. This pattern is especially clear in EIHP-FastMotion, where the right and left feet have the largest errors. EIHP-Visibility shows the same tendency, although its lower-body errors are smaller overall, indicating that distal-joint estimation remains a main source of error for the fusion model.

Table~\ref{tab:lighting_results} breaks down the EIHP-Visibility results by lighting condition. Ours (Fusion) achieves the best MPJPE and PA-MPJPE in all three conditions. Compared with Ours (Event), it reduces MPJPE and PA-MPJPE from 122.83/72.59~mm to 119.03/68.74~mm in bright scenes, from 115.79/73.43~mm to 111.69/66.35~mm in somewhat-dark scenes, and from 143.43/81.35~mm to 140.03/73.30~mm in dark scenes. These correspond to MPJPE reductions of 3.1\%, 3.5\%, and 2.4\%, respectively, and PA-MPJPE reductions of 5.3\%, 9.6\%, and 9.9\%. The fusion model has its highest errors in the dark condition and its lowest errors in the somewhat-dark condition, indicating that lighting is not the only factor determining the difficulty of these sequences.

\section{Data Collection and Preprocessing}
\label{sec:exp_env}

\begin{figure}[!t]
    \centering
    \includegraphics[width=\columnwidth,keepaspectratio]{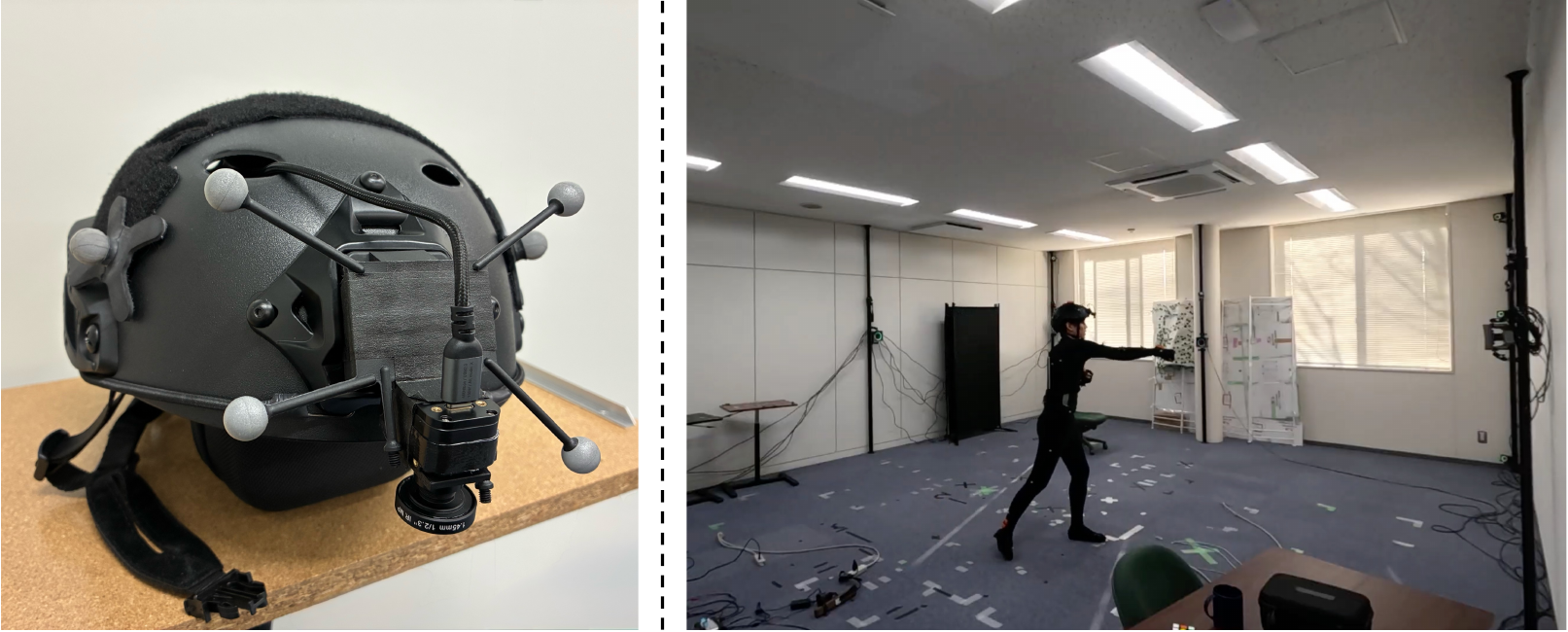}
    \caption{Experimental setup. \textbf{Left:} HMD device mounted on a helmet with detachable optical markers for camera pose and head pose estimation. \textbf{Right:} Indoor experimental environment with an OptiTrack motion capture system (16 cameras), furniture for interaction scenes, and subjects wearing the body suit and helmet equipped with six IMU sensors.}
    \label{fig:exp_env}
\end{figure}

\noindent\textbf{Headset and markers.}
Figure~\ref{fig:exp_env} shows the head-mounted device (HMD) mounted on a helmet (left) and the experimental environment (right).
The HMD is equipped with optical markers for estimating the camera and head poses.
The camera and helmet markers are detachable and physically separated so that they can be recognized independently.
Camera markers are required to determine the camera position used to generate the 2D human body mask, while the head markers are combined with the optical marker-based body suit to obtain SMPL-X and joint ground-truth annotations.

\noindent\textbf{Recording environment.}
The experiments were conducted in an indoor room large enough for subjects to move freely.
Tables, chairs, and other objects were placed in the room to capture interaction scenes.
An OptiTrack motion capture system with 16 cameras~\citep{OptiTrack_MotionCapture} recorded the marker data used to extract SMPL-X parameters and joint information.
Six IMU sensors were rigidly attached to the body suit and helmet.

\par\addvspace{5pt}
\noindent\textbf{Synchronization and Preprocessing.}
Using a unified system clock, we synchronized OptiTrack, the IMU data, and an LED light used for detection by the event camera.
To obtain accurate 2D joint coordinates from 3D world positions, we first estimated the camera extrinsics via the efficient Perspective-n-Point (EPnP) algorithm~\citep{Lepetit2009EPnP} using 2D--3D point correspondences.
The 3D joints were then projected onto the image plane using the estimated extrinsics and the calibrated fisheye camera intrinsics.

\noindent\textbf{Infrared suppression.}
Both setups place an infrared-cut filter between the lens and the event camera.
The OptiTrack system uses near-infrared illumination for marker tracking, making its pose capture less dependent on visible-light illumination than conventional RGB capture.
However, event sensors can also respond to near-infrared wavelengths. Without filtering, the motion-capture illumination could generate additional events and provide visual cues unavailable to a conventional RGB camera.
We therefore use an IR-cut filter to suppress these components and maintain a stricter comparison with exocentric RGB observations.

\noindent\textbf{Event-camera response.}
The robustness of event cameras under difficult illumination does not arise solely from their spectral sensitivity.
Unlike frame-based RGB cameras, which measure absolute image intensity integrated over an exposure interval, event cameras respond asynchronously to changes in log intensity at each pixel.
An event is triggered when the change in log intensity since the previous event exceeds a contrast threshold.
Thus, even after near-infrared suppression, event cameras retain their high-dynamic-range and low-light advantages as a consequence of their sensing mechanism.

\begin{table*}[!t]
\centering
\caption{Robustness analysis of Ours (Fusion) under 16 IMU configurations on the first cross-subject fold of EIHP-FastMotion and EIHP-Visibility. Event Only is included as the zero-IMU configuration. Each configuration-specific model is trained until validation performance converges. The best and second-best results are shown in bold and underlined, respectively.}
\label{tab:imu_config}
\setlength{\tabcolsep}{3pt}
\scriptsize
\resizebox{\textwidth}{!}{%
\begin{tabular}{lll|cc|cc}
\toprule
\multirow{2}{*}{Configuration} & \multirow{2}{*}{Active IMU Locations} & \multirow{2}{*}{\# IMUs} & \multicolumn{2}{c|}{EIHP-FastMotion} & \multicolumn{2}{c}{EIHP-Visibility} \\
\cmidrule(lr){4-5} \cmidrule(lr){6-7}
& & & MPJPE $\downarrow$ & PA-MPJPE $\downarrow$ & MPJPE $\downarrow$ & PA-MPJPE $\downarrow$ \\
\midrule
Event Only & -- & 0 & 188.66 & 70.80 & 116.25 & 66.75 \\
Event + IMU & Head & 1 & 181.45 & 74.64 & 117.63 & 66.61 \\
Event + IMU & Pelvis & 1 & 182.56 & 74.37 & 114.97 & 66.78 \\
Event + IMU & Wrist & 2 & 180.47 & 67.66 & 111.93 & 66.44 \\
Event + IMU & Ankle & 2 & 176.26 & 62.47 & 110.51 & 61.57 \\
Event + IMU & Head, Pelvis & 2 & 181.31 & 71.44 & 112.52 & 65.63 \\
Event + IMU & Head, Ankle & 3 & 180.25 & 61.12 & 110.47 & 58.95 \\
Event + IMU & Head, Wrist & 3 & 180.49 & 66.04 & 114.09 & 63.74 \\
Event + IMU & Pelvis, Ankle & 3 & 179.68 & 61.29 & \underline{108.98} & \underline{58.94} \\
Event + IMU & Pelvis, Wrist & 3 & 179.66 & 65.89 & 113.01 & 64.82 \\
Event + IMU & Ankle, Wrist & 4 & 176.55 & 55.11 & \textbf{108.94} & \textbf{58.91} \\
Event + IMU & Head, Pelvis, Ankle & 4 & 178.79 & 59.56 & 112.18 & 63.37 \\
Event + IMU & Head, Pelvis, Wrist & 4 & 178.98 & 64.93 & 112.42 & 63.92 \\
Event + IMU & Head, Ankle, Wrist & 5 & 175.49 & \underline{54.22} & 110.67 & 61.00 \\
Event + IMU & Pelvis, Ankle, Wrist & 5 & \underline{175.35} & 54.46 & 112.13 & 63.70 \\
Event + IMU & Head, Pelvis, Ankle, Wrist & 6 (Full) & \textbf{173.90} & \textbf{53.68} & 111.19 & 62.09 \\
\bottomrule
\end{tabular}
}
\end{table*}

\par\addvspace{5pt}
\noindent\textbf{Computational Resources.}
For our experiments, we used a system equipped with an NVIDIA GeForce RTX 5090 with 32~GB of video random-access memory (VRAM), Intel Core i9-14900K CPU, and 128~GB of random-access memory (RAM). Methods that use only IMUs can further reduce VRAM and RAM usage.

\section{IMU Configuration Analysis}
\label{sec:imu_config}
\noindent\textbf{Experimental Setup.}
EvEgoIMU can be adapted to configurations containing one to six IMUs. We first pre-train the Event Encoder and IMU Encoder using the six calibrated sensor locations, then fine-tune a multimodal model for each selected sensor subset. During fine-tuning, the joint-query cross-attention learns to associate the available IMU tokens with body-joint representations. Each model is trained until validation performance converges, and all experiments use the same training, validation, and test splits.

\noindent\textbf{Result.}
Table~\ref{tab:imu_config} compares Event Only with 15 event and IMU configurations. This analysis quantifies how performance changes with the number and placement of body-worn IMUs. The EIHP-Visibility results show that inertial measurements complement event observations, with strategically placed lower-body sensors providing cues that are weak or unavailable in the body-facing event view. Together, these comparisons show the accuracy obtained by each tested, separately fine-tuned configuration.

\begin{figure*}[!t]
    \centering
    \includegraphics[width=\textwidth,height=0.42\textheight,keepaspectratio]{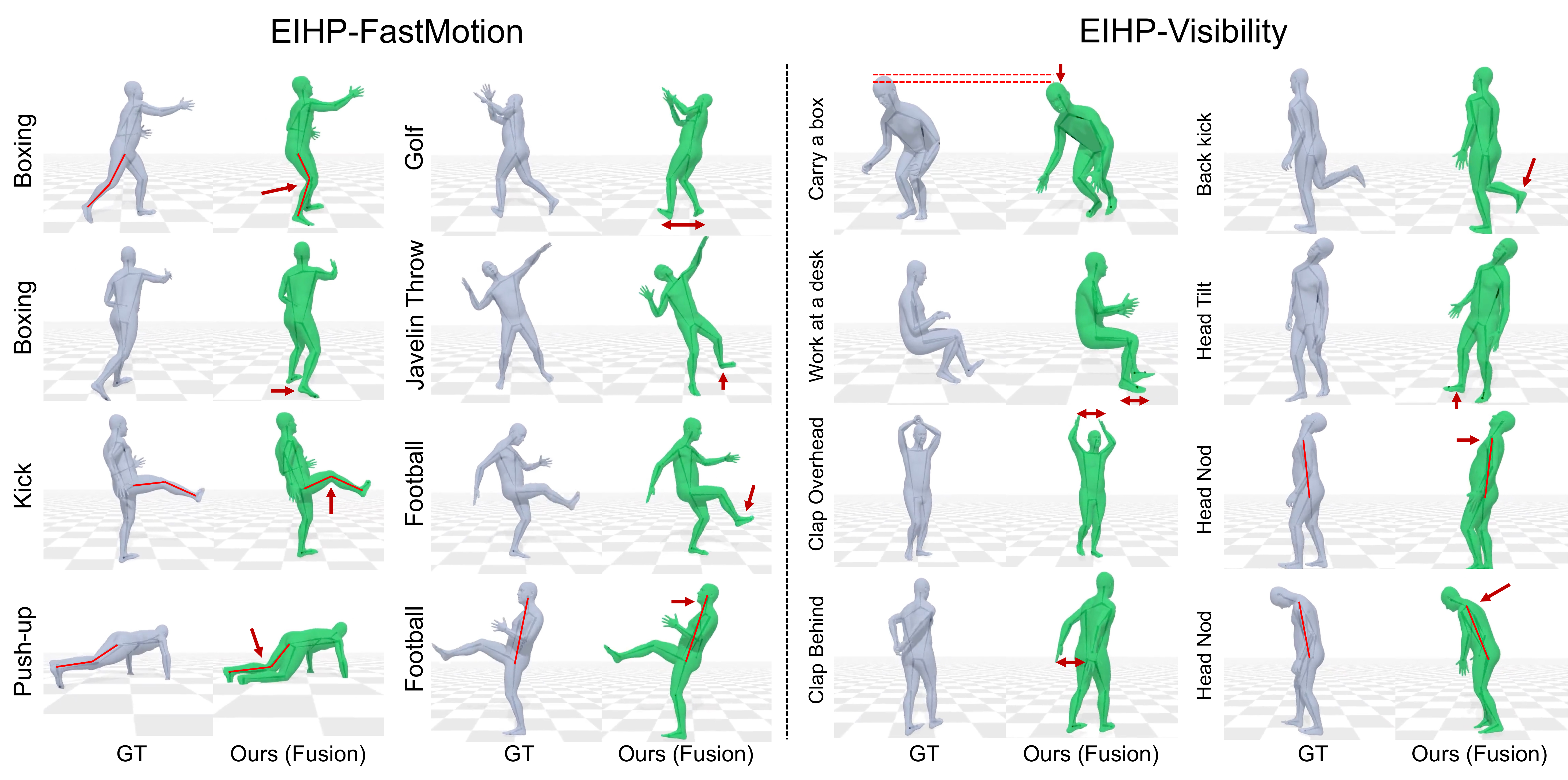}
    \caption{Representative failure cases of Ours (Fusion) compared with the ground truth. Arrows and circles indicate inaccurate joint positions.}
    \label{fig:failure_cases}
\end{figure*}

\section{Failure Cases}
\label{sec:failure_cases}
Figure~\ref{fig:failure_cases} compares representative predictions from Ours (Fusion) with the ground truth. On EIHP-FastMotion, the arm motion is generally recovered in Boxing, Golf, and Javelin Throw, but the foot positions can be inaccurate when the feet are outside the camera's field of view and the corresponding IMUs exhibit little motion. In Kick, Push-up, and Football, the model detects that the legs are raised but can misestimate the degree of leg flexion. In some Football sequences, the head is also estimated too far backward, resulting in a backward-leaning pose.

On EIHP-Visibility, the estimated head position can be displaced in Carrying a Box. In Working at a Desk and Back Kick, the legs beneath the desk or raised behind the wearer are not visible to the camera, leaving their positions to be inferred primarily from the IMUs; the resulting estimates can therefore deviate slightly from the ground truth. In Clap Overhead and Clap Behind, the hands may remain separated at the moment of contact because the method does not explicitly model hand contact. Finally, the strong camera motion in Head Tilt and Head Nod can move the feet outside the field of view, leading to small foot-position errors. The model can also fail to recover the neck orientation, causing the estimated body to lean.

\section{Broader Impacts}
\label{sec:broader_impacts}
Our egocentric 3D human pose estimation framework offers significant positive societal impacts, particularly in healthcare, sports analysis, and immersive XR experiences, by enabling accurate motion capture in unconstrained, real-world environments without relying on expensive and bulky external setups. However, we must also consider potential negative impacts. Wearable sensors, including event cameras and IMUs, inherently capture behavioral and potentially biometric information, raising privacy concerns. Malicious use of continuous motion tracking could lead to unauthorized surveillance or profiling. To mitigate these risks, practical deployments of such technologies must strictly adhere to privacy-preserving data processing procedures and ensure that users provide explicit informed consent before their motion data is recorded.

\backmatter

\section*{Declarations}

\noindent\textbf{Funding.}
This work was partially supported by JST FOREST Program JPMJFR242I. Wataru Ikeda was supported by JST BOOST, Japan Grant Number JPMJBS2409.

\noindent\textbf{Competing interests.}
The authors declare that they have no relevant financial or non-financial interests to disclose.

\noindent\textbf{Ethics approval and consent to participate.}
The study was approved by the Ethics Committee of the Faculty of Science and Technology, Keio University.
All participants provided written informed consent prior to participation.
Participants were informed about the purpose and procedures of the study,
the handling of recorded data, and their right to withdraw from the study
at any time without disadvantage.

\noindent\textbf{Consent for publication.}
Written informed consent for the publication of recorded data was obtained
from all participants whose data are presented or made publicly available
in this work. Data were published only in accordance with each
participant's selected consent conditions.

\noindent\textbf{Data availability.}
The two datasets will be made publicly available upon publication under the Creative Commons Attribution-NonCommercial 4.0 International (CC BY-NC 4.0) License.

\noindent\textbf{Materials availability.}
The wearable acquisition hardware and calibration procedure are described in the manuscript.

\noindent\textbf{Code availability.}
The source code, trained-model configurations, and evaluation scripts will be made publicly available upon publication.

\noindent\textbf{Author contributions.}
Wataru Ikeda (WI), Ryosuke Hori (RH), Mariko Isogawa (MI), and Vladislav Golyanik (VG) contributed as follows. Conceptualization: VG, MI, WI, and RH; Methodology: VG, WI, RH, and MI; Software: WI and RH; Validation: WI, RH, MI, and VG; Formal analysis: WI, RH, and VG; Investigation: WI and RH; Resources: MI and VG, including the MPI headset and institutional resources; Data curation: WI and RH; Writing--original draft: WI; Writing--review \& editing: all authors; Visualization: WI and RH; Supervision: MI; Project administration: MI, VG, and WI; Funding acquisition: MI and VG. All authors read and approved the final manuscript.

\bibliography{main}

\end{document}